\documentclass[10pt,conference,letterpaper]{IEEEtran}

\usepackage{cite}
\usepackage{amsmath,amssymb,amsfonts}
\usepackage{graphicx}
\usepackage{textcomp}
\usepackage{algorithm}
\usepackage{algpseudocode}
\usepackage{placeins}
\usepackage[hidelinks]{hyperref}

\DeclareMathOperator*{\argmin}{arg\,min}
\DeclareMathOperator{\prox}{prox}

\newcommand{\R}{\mathbb{R}}
\newcommand{\E}{\mathbb{E}}
\newcommand{\norm}[1]{\left\lVert #1 \right\rVert}

\newtheorem{theorem}{Theorem}
\newtheorem{lemma}{Lemma}
\newtheorem{assumption}{Assumption}
\newtheorem{problem}{Problem}
\newtheorem{definition}{Definition}
\begin{document}

\title{Operator-Norm Robust LASSO: A Precise Analysis and an AMP-style Algorithm}

\author{
\IEEEauthorblockN{Vikrant~Malik and Babak~Hassibi}
\IEEEauthorblockA{
Department of Electrical Engineering\\
California Institute of Technology (Caltech)\\
Pasadena, CA, USA\\
\{vmalik,hassibi\}@caltech.edu}
}

\maketitle

\begin{abstract}

In sparse signal recovery, uncertainty in the sensing matrix can significantly affect the estimator,
even when the measurement noise is small. An approach to alleviate this issue
is robust regression, which minimizes the worst-case residual over bounded perturbations
of the data matrix. In this work, we use the Convex Gaussian Min--max Theorem (CGMT) to study an operator-norm
robust LASSO for sparse linear regression with adversarial uncertainty in the measurement
operator. The analysis yields a precise characterization of the asymptotic error of
such robust estimators. Furthermore, the CGMT stationarity equations
reveal a finite-dimensional fixed point for the robust estimator. While standard first-order methods
can solve the robust objective, this fixed point naturally yields a nonseparable AMP-style algorithm
for computing the robust estimator. Numerical experiments
demonstrate that our scalar prediction captures the error trend under isotropic attacks,
and that the derived iteration matches the optimal objective values of standard solvers
like FISTA and PDHG in substantially fewer iterations.

\end{abstract}


\section{Introduction}
\label{sec:introduction}
Signal recovery from noisy linear measurements is a central problem in
high-dimensional statistics, information theory, and machine learning.
Given observations of the form $y=Ax_0+w$, with
$A\in\R^{m\times n}$, $x_0\in\R^n$, and $y,w\in\R^m$, the goal is to
reconstruct the unknown signal $x_0$ from $m$ measurements in ambient
dimension $n$. This model captures a wide range of
applications, including compressed
sensing, sparse regression, imaging, wireless communication, and
feature selection in modern data analysis.

In many of these applications the matrix $A$ is itself an
estimated object rather than an exact description of the
measurement mechanism.  Calibration errors, model mismatch, covariate
drift, and adversarial changes to $A$ can change the
nominal model to $y=(A+\Delta)x_0+w$, where the induced error
$\Delta x_0$ is signal-dependent and need not look like independent
additive noise.  This motivates the following robust estimator that hedges
against a prescribed ambiguity set for the operator.
\begin{problem}[Operator-norm robust LASSO]
\label{prob:opnorm_robust_lasso}
Let $A\in\R^{m\times n}$ have i.i.d. entries
$A_{ij}\sim\mathcal{N}(0,1/m)$, with $A$ independent
of $(x_0,w)$.  For a robustness radius
$\rho > 0$ and regularization parameter $\lambda>0$, compute
\begin{equation}
\label{eq:opnorm_robust_lasso_minmax}
  \hat{x}_\rho \in
  \arg\min_{x\in\R^n}\max_{\norm{\Delta}_{\mathrm{op}}\le \rho}
  \left\{
  \frac12\norm{y-(A+\Delta)x}_2^2+\lambda\norm{x}_1
  \right\}.
\end{equation}
\end{problem}

Robust least-squares estimators with norm-bounded data uncertainty have been studied
by El Ghaoui and Lebret \cite{elghaoui1997robust}, and extended to
regularized robust design criteria by Sayed, Nascimento, and Cipparrone
\cite{sayed2002regularized}.  In sparse regression, Xu, Caramanis, and
Mannor related LASSO to robust least squares under feature
disturbances \cite{xu2008robust}, Yang and Xu developed a unified robust
model for LASSO-like penalties \cite{yang2013unified}, and Bertsimas
and Copenhaver characterized when robustification and regularization are
equivalent \cite{bertsimas2018characterization}.  Related
high-dimensional work treats noisy or corrupted covariates through
matrix-uncertainty and errors-in-variables estimators
\cite{rosenbaum2010sparse,belloni2017linear}, or through algorithms
designed for adversarial sparse-regression corruption
\cite{chen2013robust}.  The estimator studied here, defined in Problem~\ref{prob:opnorm_robust_lasso}, follows the same
robust-optimization structure, but places the ambiguity set directly on
the full measurement operator through a spectral-norm ball. The robust-regression results
\cite{xu2008robust,yang2013unified,bertsimas2018characterization}
study non-squared analogues of
Problem~\ref{prob:opnorm_robust_lasso}, where eliminating the
adversary gives the additive simplification
\[
  \max_{\norm{\Delta}_{\mathrm{op}}\le\rho}
  \norm{y-(A+\Delta)x}_2
  =
  \norm{y-Ax}_2+\rho\norm{x}_2 .
\]
These papers do not treat the squared operator-norm formulation in
Problem~\ref{prob:opnorm_robust_lasso}, where the same simplification is
inside a square: expanding
$\frac12(\norm{y-Ax}_2+\rho\norm{x}_2)^2$ produces the coupling term
$\rho\norm{x}_2\norm{y-Ax}_2$.  This residual--signal coupling complicates both the asymptotic
analysis and the derivation of an AMP-style fixed point for this problem.

The coupling above motivates an asymptotic analysis that can track the
residual and signal norms jointly.  A large body of recent work has
developed such precise descriptions for high-dimensional convex
estimators when $m$ and $n$ grow proportionally.
Two common techniques in these settings are the {Convex Gaussian Min--max Theorem (CGMT)}, which extends Gordon's Gaussian min--max comparison
principle \cite{gordon1985inequalities,stojnic2013framework,
thrampoulidis2015regularized,thrampoulidis2018mestimators}, and {Approximate Message Passing (AMP)},
whose iterates admit scalar state-evolution limits
\cite{DMM09,BM11,javanmard2013stateevolution,rangan2011generalized}.
For Gaussian designs, these methods can often characterize properties of these
high-dimensional estimators using a small number of scalar parameters.
Recent universality results have also shown that, in related linear learning
settings, Gaussian predictions can extend to non-Gaussian feature
distributions \cite{ghane2024transfer,ghane2026diffusion}.
Those parameters determine quantities such as the norm and distribution of
the recovered signal, various margins, prediction error, and the classification
error \cite{thrampoulidis2018mestimators,BM11}.  CGMT analyses cover
broad classes of convex losses and regularizers
\cite{thrampoulidis2018mestimators}, as well as nonlinear Gaussian
models \cite{thrampoulidis2019lifting}, binary and Gaussian-mixture
classification \cite{taheri2020optimality,kini2020analytic,
deng2019double}, ridge-regularized ERM for generalized linear models
\cite{taheri2021fundamental}, multiclass classification
\cite{thrampoulidis2020multiclass}, and distributionally robust binary
learning \cite{malik2026dro}.  Related sharp characterizations have
also been obtained for regression-style classifiers under
Gaussian-mixture models \cite{akhtiamov2023regularized} and for
parameter estimation from binary observations \cite{taheri2020sharp}.

Despite their common asymptotic predictions, CGMT and AMP have usually
been viewed as tools of a different nature.  The CGMT is a static
comparison theorem.  It compares a
Primary Optimization \eqref{eq:po} (PO) with an Auxiliary Optimization \eqref{eq:aux} (AO):
\begin{align}
\Phi(A)&=\min_{w\in\mathcal{S}_w}\max_{u\in\mathcal{S}_u}\;
u^\top A w+\psi(w,u), \label{eq:po}\\
\phi(g,h)&=\min_{w\in\mathcal{S}_w}\max_{u\in\mathcal{S}_u}\;
\norm{w}_2\, g^\top u+\norm{u}_2\, h^\top w+\psi(w,u),
\label{eq:aux}
\end{align}
where $A, g,$ and $h$ have i.i.d.\ standard normal entries.  Under convexity
and compactness assumptions, the optimal values of \eqref{eq:po} and \eqref{eq:aux} concentrate together,
and properties of optimizers can be transferred from the AO to the PO.
This is stated formally later in Theorem~\ref{thm:cgmt}.
The analytic simplification in the AO comes from the
replacement of the matrix bilinear term $u^\top A w$ by the two
decoupled Gaussian terms $\norm{w}_2 g^\top u$ and
$\norm{u}_2 h^\top w$.  This decoupling makes the AO amenable to
analysis.

AMP, on the other hand, is an algorithmic framework for
high-dimensional estimation whose iterates are tracked by scalar state
evolution equations.  It was introduced for compressed sensing by
Donoho, Maleki, and Montanari \cite{DMM09}; its state evolution was
formalized in \cite{BM11} and then used to derive the asymptotic risk of
the LASSO for Gaussian designs \cite{bayati2012lasso}.  Later work
extended state evolution to broader AMP recursions and spatially
coupled matrices
\cite{javanmard2013stateevolution,donoho2013information}, proved
universality for related dynamics \cite{bayati2015universality}, and
treated non-separable nonlinearities \cite{berthier2020state}.  Variants
include GAMP for generalized linear models with separable input and
output channels \cite{rangan2011generalized}, D-AMP with general
denoisers \cite{metzler2016denoising}, VAMP for
right-orthogonally invariant designs \cite{rangan2019vamp}, and OAMP
for unitarily-invariant or ill-conditioned transforms
\cite{ma2017orthogonal}.  For regularized linear regression, the standard AMP
recursion with $m/n\to\delta$ is
\begin{align}
  v^t &= x^t+A^\top z^t,\label{eq:ampv1}\\
  x^{t+1} &= \eta_t(v^t),\label{eq:ampx1}\\
  z^t &= y-Ax^t+
  \underbrace{\frac{1}{\delta}z^{t-1}
  \bigl\langle\eta_{t-1}'(v^{t-1})\bigr\rangle}
  _{\text{Onsager correction}},\label{eq:ampz1}
\end{align}
where $\eta_t$ is a coordinatewise denoising function and
$\langle\cdot\rangle$ denotes the empirical average.  Relative to ISTA,
the key difference is the Onsager correction in the residual update. The
motivation for this term is to cancel the correlation that the previous
iterates build with the measurement matrix $A$.  This decorrelation
makes the effective input to the denoiser behave asymptotically as the
true signal plus independent Gaussian noise, and is one reason AMP can
be much faster than generic first-order solvers such as ISTA and FISTA
\cite{DDD04,BeckTeboulle09} on large Gaussian designs.

Note that Problem~\ref{prob:opnorm_robust_lasso} is not directly covered by these
classical separable AMP/GAMP templates: after eliminating the
adversary term in Problem~\ref{prob:opnorm_robust_lasso}, the objective contains the term
$(\norm{y-Ax}_2+\rho\norm{x}_2)^2$, which couples the residual and
signal norms globally.

\subsection{Contributions}

The main contributions of this paper are as follows.
\begin{itemize}
\item We analyze Problem~\ref{prob:opnorm_robust_lasso} in the
proportional Gaussian design regime.  We first derive
the corresponding CGMT primary and auxiliary optimizations and reduce
the AO to a scalar saddle problem.  This gives the scalar CGMT
prediction for the asymptotic normalized squared error in
Theorem~\ref{thm:opnorm_error_magnitude}.
\item We derive an AMP-style algorithm for this robust
objective.  Under the assumptions of
Theorem~\ref{thm:opnorm_amp_fixed_points}, we obtain an appropriate
proximal operator and Onsager coefficient from the CGMT,
leading to a nonseparable update rule.
We further derive an iteration that applies to both
zero and nonzero residuals.
We then provide numerical comparisons with solvers like PDHG \cite{chambolle2011first} and
FISTA. The proposed AMP-type iteration reaches the same objective values on structured
adversarial perturbations in substantially fewer iterations than FISTA and PDHG in the
tested regimes.
\end{itemize}

\subsection{Organization}

The rest of the paper is organized as follows.  Section~\ref{sec:setup}
introduces the notation, the operator-norm robust LASSO, and the CGMT
framework used throughout the analysis.  It then derives the PO, AO,
scalar saddle point, and error-magnitude prediction.
Section~\ref{sec:algorithm} derives the fixed point equations suggested by the CGMT
framework.  Section~\ref{sec:numerics} describes
numerical experiments comparing the scalar prediction and the proposed
algorithm against other solvers.  Section~\ref{sec:f} summarizes the
conclusions and lists open directions.
The appendices provide the derivations and proofs.

\section{Problem Setup and CGMT Analysis}
\label{sec:setup}

\subsection{Notation}
For a vector $a\in\R^N$, write
$\langle a\rangle=N^{-1}\sum_{i=1}^N a_i$.  We write
$X\sim p_X$ to denote that $X$ has law $p_X$, and reserve $Z$ for a
standard normal random variable independent of all other scalar
variables unless stated otherwise. The symbols
$\xrightarrow{p}$ and $\xrightarrow{\mathrm{a.s.}}$ denote
convergence in probability and almost sure convergence, respectively.
Throughout, for a function $f:\R\to(-\infty,\infty]$
we define for $x \in \R^n$,
$F(x)=\sum_{i=1}^n f(x_i)$.  The scalar proximal map associated with
$f$ is
\begin{equation}\label{eq:prox}
  \begin{aligned}
  \eta(v;\theta)
  &=\prox_{\theta f}(v)\\
  &:=\argmin_{x\in\R}
  \left\{\frac12(x-v)^2+\theta f(x)\right\},
  \quad \theta>0 .
  \end{aligned}
\end{equation}
We apply $\eta$ coordinatewise to vectors.  For $f(x)=|x|$, so that
$F(x)=\norm{x}_1$, the proximal map is soft thresholding:
\begin{equation}
\label{eq:soft_threshold}
  S_\theta(v)_i
  :=
  \operatorname{sign}(v_i)(|v_i|-\theta)_+,
  \qquad
  \prox_{\theta\norm{\cdot}_1}(v)=S_\theta(v).
\end{equation}

\subsection{Operator-Norm Robust LASSO}
\label{sec:opnorm_robust_lasso}

In this subsection, we present a simpler form of
Problem~\ref{prob:opnorm_robust_lasso} that will
be used in the CGMT analysis.  The inner maximization over the
spectral-norm ball admits a closed form, as shown in the following
lemma.

\begin{lemma}[Eliminating the operator-norm adversary]
\label{lem:opnorm_adversary}
For every $x\in\R^n$,
\begin{equation}
  \label{eq:opnorm_robust_lasso_equiv1}
  \max_{\norm{\Delta}_{\mathrm{op}}\le \rho}
  \norm{y-(A+\Delta)x}_2
  =
  \norm{y-Ax}_2+\rho\norm{x}_2 .
\end{equation}
Consequently, \eqref{eq:opnorm_robust_lasso_minmax} is equivalent to
\begin{equation}
\label{eq:opnorm_robust_lasso_equiv}
  \hat{x}_\rho \in
  \arg\min_{x\in\R^n}
  \left\{
  \frac12\bigl(\norm{y-Ax}_2+\rho\norm{x}_2\bigr)^2
  +\lambda\norm{x}_1
  \right\}.
\end{equation}
\end{lemma}

\emph{Proof:}
Fix $x$ and write $r=y-Ax$.  For any feasible perturbation,
the triangle inequality gives
\[
\begin{aligned}
  \norm{y-(A+\Delta)x}_2
  &=
  \norm{r-\Delta x}_2 \\
  &\le
  \norm{r}_2+\norm{\Delta x}_2 \\
  &\le
  \norm{r}_2+\rho\norm{x}_2 .
\end{aligned}
\]
This proves the upper bound.

It remains to show that the bound is attainable.  If $x=0$, then
$\Delta x=0$ for every feasible $\Delta$, so \eqref{eq:opnorm_robust_lasso_equiv1} is immediate.
Now suppose $x\neq0$.  If $r\neq0$, set
\[
  d=-\rho\norm{x}_2\frac{r}{\norm{r}_2}.
\]
If $r=0$, take any $d\in\R^m$ with
$\norm{d}_2=\rho\norm{x}_2$.  In either case define the rank-one matrix
\[
  \Delta=\frac{d x^\top}{\norm{x}_2^2}.
\]
Then $\Delta x=d$ and
$\norm{\Delta}_{\mathrm{op}}=\norm{d}_2/\norm{x}_2\le\rho$.  Moreover,
$\norm{r-d}_2=\norm{r}_2+\rho\norm{x}_2$, so the upper bound is achieved.
This proves \eqref{eq:opnorm_robust_lasso_equiv1}.  Since
$t\mapsto t^2/2$ is increasing on
$[0,\infty)$ and $\lambda\norm{x}_1$ does not depend on $\Delta$,
substituting \eqref{eq:opnorm_robust_lasso_equiv1} into \eqref{eq:opnorm_robust_lasso_minmax} gives
\eqref{eq:opnorm_robust_lasso_equiv}. \hfill$\square$

\begin{assumption}[Nonzero robust-LASSO regime]
\label{asm:opnorm_nonzero}
We assume $y\neq0$ and
\begin{equation}
\label{eq:opnorm_nonzero_regime}
  \rho
  <
  \frac{\norm{S_\lambda(A^\top y)}_2}{\norm{y}_2}.
\end{equation}
Appendix~\ref{app:opnorm_zero_solution} shows that
\eqref{eq:opnorm_nonzero_regime} excludes the trivial
zero-solution regime.
\end{assumption}

\subsection{CGMT Framework}
In this subsection we revisit the CGMT framework, and then specialize it
to Problem~\ref{prob:opnorm_robust_lasso}.  The CGMT is formally stated as follows.
\begin{theorem}[CGMT \cite{thrampoulidis2018mestimators}]
\label{thm:cgmt}
Let $S_w, S_u$ be convex compact sets, $\psi$ be continuous and
convex-concave on $S_w \times S_u$, and $G$, $g$ and $h$ all have
entries i.i.d.\ standard normal. Let $S$ be an arbitrary open subset
of $S_w$ and $S^c := S_w \setminus S$. Denote by $\Phi_{S^c}(G)$ and
$\phi_{S^c}(g,h)$ the optimal costs of the PO \eqref{eq:po} and AO
\eqref{eq:aux}, respectively, when $w$ is minimized over $S^c$. Let
$w_\Phi(G)$ denote a minimizer of the PO \eqref{eq:po}. If there exist
constants $\bar{\phi} < \bar{\phi}_{S^c}$ such that
$\phi(g,h) \xrightarrow{p} \bar{\phi}$, and
$\phi_{S^c}(g,h) \xrightarrow{p} \bar{\phi}_{S^c}$, then
\[
\lim_{n\to\infty} \mathbb{P}\!\bigl(w_{\Phi}(G) \in S\bigr) = 1 .
\]
\end{theorem}

\noindent
We will now use Lemma~\ref{lem:opnorm_adversary} to rewrite Problem~\ref{prob:opnorm_robust_lasso} in the CGMT form
required to invoke Theorem \ref{thm:cgmt}.

\begin{lemma}[CGMT PO and AO for operator-norm robust LASSO]
\label{lem:opnorm_cgmt_po_ao}
Set $x=x_0+e$, $y=Ax_0+w$, and $G=\sqrt{m}A$.
Then the operator-norm robust LASSO in
Problem~\ref{prob:opnorm_robust_lasso} is equivalent to the primary optimization
\begin{equation}
\label{eq:opnorm_po}
\begin{aligned}
\Phi_\rho(G)
  =\min_{e}\max_{\substack{\alpha\ge0\\ \norm{u}_2\le\alpha}}
  \Bigl\{
  &\frac{1}{\sqrt{m}}u^\top G e-u^\top w\\
  &+\rho\alpha\norm{x_0+e}_2\\
  &-\frac12\alpha^2+\lambda\norm{x_0+e}_1
  \Bigr\}.
\end{aligned}
\end{equation}
The corresponding auxiliary optimization in Theorem~\ref{thm:cgmt} is
\begin{equation}
\label{eq:opnorm_ao}
\begin{aligned}
\phi_\rho(g,h)
  =\min_{e}\max_{\substack{\alpha\ge0\\ \norm{u}_2\le\alpha}}
  \Bigl\{
  &\frac{\norm{e}_2}{\sqrt{m}}g^\top u
  +\frac{\norm{u}_2}{\sqrt{m}}h^\top e\\
  &-u^\top w\\
  &+\rho\alpha\norm{x_0+e}_2\\
  &-\frac12\alpha^2+\lambda\norm{x_0+e}_1
  \Bigr\},
\end{aligned}
\end{equation}
where $g\sim\mathcal{N}(0,I_m)$ and $h\sim\mathcal{N}(0,I_n)$ are
independent of each other and of $(x_0,w)$.
\end{lemma}

\emph{Proof:}
Let
\[
  r(e):=Ax-y=\frac{1}{\sqrt{m}}G e-w.
\]
By Lemma~\ref{lem:opnorm_adversary}, the original robust min--max
problem is equivalent to
\[
  \min_e
  \left\{
  \frac12\bigl(\norm{r(e)}_2+\rho\norm{x_0+e}_2\bigr)^2
  +\lambda\norm{x_0+e}_1
  \right\}.
\]
For $a,b\ge0$,
\[
  \frac12(a+b)^2
  =
  \max_{\alpha\ge0}
  \left\{\alpha a+\alpha b-\frac12\alpha^2\right\}.
\]
Using this with $a=\norm{r(e)}_2$ and
$b=\rho\norm{x_0+e}_2$, and then using
$\alpha\norm{r(e)}_2=
\max_{\norm{u}_2\le\alpha}u^\top r(e)$, gives, with
$r=r(e)$ and $x=x_0+e$,
\[
\frac12\bigl(\norm{r}_2+\rho\norm{x}_2\bigr)^2
=
\max_{\alpha\ge0,\;\norm{u}_2\le\alpha}
\left\{u^\top r+\rho\alpha\norm{x}_2-\frac12\alpha^2\right\}.
\]
This gives the primary optimization \eqref{eq:opnorm_po}.  The
auxiliary optimization \eqref{eq:opnorm_ao} is obtained using the
replacement
\[
  \frac{1}{\sqrt m}u^\top G e
  \quad\longmapsto\quad
  \frac{\norm{e}_2}{\sqrt m}g^\top u
  +\frac{\norm{u}_2}{\sqrt m}h^\top e.
\]

\begin{definition}[Scalar performance optimization]
\label{def:opnorm_spo}
Fix $\rho,\lambda>0$.
Assume that $m/n\to\delta\in(0,\infty)$, that
$A_{ij}\sim\mathcal{N}(0,1/m)$, and that the empirical laws of $x_0$
and $w$ converge in probability, including convergence
of second moments, to the laws of scalar random
variables $X_0$ and $W$, with $\E[X_0^2]<\infty$ and
$\E[W^2]=\sigma_w^2<\infty$.  Let
$Z\sim\mathcal{N}(0,1)$ be independent of $X_0$.  Define
\begin{equation}
\label{eq:opnorm_scalar_saddle}
  \mathsf{SPO}_\rho
  :=
  \max_{0\le\beta\le\gamma}\;
  \min_{\tau>0,\;\xi>0}
  D_\rho(\tau,\xi,\beta,\gamma),
\end{equation}
where
\begin{equation}
\label{eq:opnorm_scalar_D}
\begin{aligned}
  D_\rho(\tau,\xi,\beta,\gamma)
  &=
  \frac{\delta\beta\sigma_w^2}{2\tau}
  +\frac{\delta\beta\tau}{2}
  -\frac{\delta\gamma^2}{2} \\
  &\quad
  +\frac{\rho\gamma\sqrt{\delta}}{2}\xi
  -\frac{\beta\tau}{2}
  +\mathcal{M}_\rho(\tau,\xi,\beta,\gamma),
\end{aligned}
\end{equation}
and
\begin{equation}
\label{eq:opnorm_scalar_envelope}
\begin{aligned}
  \mathcal{M}_\rho(\tau,\xi,\beta,\gamma)
  &:=
  \E\!\left[
  \min_{x\in\R}
  \left\{
  \frac{\beta}{2\tau}(x-X_0-\tau Z)^2\right.\right.\\
  &\hspace{5.0em}\left.\left.
  +\frac{\rho\gamma\sqrt{\delta}}{2\xi}x^2
  +\lambda|x|
  \right\}
  \right].
\end{aligned}
\end{equation}
If the saddle points of \eqref{eq:opnorm_scalar_saddle}
exist and have a unique value of $\tau$, denote it by
$\tau_\rho^*$, and define the predicted normalized squared error
\begin{equation}
\label{eq:opnorm_predicted_mse}
  \mathcal{E}_\rho^2
  :=
  \delta\bigl((\tau_\rho^*)^2-\sigma_w^2\bigr).
\end{equation}
\end{definition}

The derivation of \eqref{eq:opnorm_scalar_saddle} from the AO is given
in Appendix~\ref{app:opnorm_scalar_derivation}.  The role of this
scalar optimization is analogous to the Scalar Performance
Optimization in the regularized M-estimator analysis of
\cite{thrampoulidis2018mestimators}.

\begin{theorem}[CGMT prediction of the error magnitude]
\label{thm:opnorm_error_magnitude}
Let $\hat{x}_\rho$ solve
\eqref{eq:opnorm_robust_lasso_equiv}.  Suppose the hypotheses of
Definition~\ref{def:opnorm_spo} hold and that
\eqref{eq:opnorm_scalar_saddle} has a unique value $\tau_\rho^*$.  Then
\begin{equation}
\label{eq:opnorm_error_magnitude}
  \frac{1}{n}\norm{\hat{x}_\rho-x_0}_2^2
  \xrightarrow{p}
  \mathcal{E}_\rho^2.
\end{equation}
\end{theorem}

\emph{Proof sketch:}
The finite-dimensional AO scalarizes to a random scalar objective whose
deterministic limit is $D_\rho$ (see
Appendix~\ref{app:opnorm_scalar_derivation}).  By the same
local-uniform convergence and separation argument used for regularized
M-estimators in \cite{thrampoulidis2018mestimators}, uniqueness of
$\tau_\rho^*$ implies that the AO optimizer satisfies
\[
  \sigma_w^2+\frac{\norm{e}_2^2}{m}
  \xrightarrow{p}(\tau_\rho^*)^2.
\]
The CGMT then transfers this optimizer concentration from the AO to the
PO.  Since $m/n\to\delta$,
\[
  \frac{\norm{e}_2^2}{n}
  =
  \frac{m}{n}\frac{\norm{e}_2^2}{m}
  \xrightarrow{p}
  \delta\bigl((\tau_\rho^*)^2-\sigma_w^2\bigr)
  =
  \mathcal{E}_\rho^2,
\]
which gives \eqref{eq:opnorm_error_magnitude}. \hfill$\square$

Theorem~\ref{thm:opnorm_error_magnitude} characterizes only the magnitude of the estimation
error.  We next turn to a different use of the same scalar AO.

\section{Algorithm Derivation}
\label{sec:algorithm}

In this section, we propose an algorithm for Problem~\ref{prob:opnorm_robust_lasso} based on the CGMT framework.
We first state the assumptions under which the CGMT PO and AO
can be compared in terms of their optimizers.  We then
derive the PO and AO stationarity conditions and use them to identify
the fixed points of the resulting iteration.  The matching assumptions
are motivated by the following high-dimensional interpretation of the CGMT: for
Gaussian designs, the PO and AO optimal values and optimizer properties
concentrate around the same deterministic scalar description.  Thus, in
the proportional limit, it is plausible to study a setting in
which there exist realizations of the auxiliary Gaussian vectors $g,h$ such that the AO and
PO select the same primal-dual solution.  Under this
matched-coupling assumption, \cite{malik2026cgmtamp} showed that, for
regularized linear regression, the AMP fixed-point equations can be
recovered from the CGMT framework.  We use the same assumption here to
compare the KKT equations of the AO and PO and derive an AMP-like
fixed-point relation.

\begin{assumption}[AO--PO matching]
\label{asm:opnorm_ao_po_matching}
Let $(e_{\rm AO}^*,\alpha_{\rm AO}^*,u_{\rm AO}^*)$ and
$(e_{\rm PO}^*,\alpha_{\rm PO}^*,u_{\rm PO}^*)$ be saddle points of
the AO \eqref{eq:opnorm_ao} and PO \eqref{eq:opnorm_po},
respectively.  Assume there exist specific auxiliary vectors $g,h$ in
\eqref{eq:opnorm_ao} such that the KKT solutions match exactly:
\begin{align*}
  e_{\rm AO}^*&=e_{\rm PO}^*=:e^*,\\
  \alpha_{\rm AO}^*&=\alpha_{\rm PO}^*=:\alpha^*,\\
  u_{\rm AO}^*&=u_{\rm PO}^*=:u^*.
\end{align*}
\end{assumption}

Assumption~\ref{asm:opnorm_ao_po_matching} implicitly couples $g$ and
$h$.  We nevertheless assume that they remain independent standard
Gaussian vectors and that $(g,h)$ is independent of $(x_0,w)$.

\begin{assumption}[Common subgradient selection]
\label{asm:opnorm_kkt_selection}
The AO and PO primal
stationarity equations select the same subgradient of the $\ell_1$
regularizer at the common optimizer.  That is, for
$x^*:=x_0+e^*$, there exists
$p^*\in\partial\norm{x^*}_1$ that satisfies both the AO and PO primal
stationarity conditions.
\end{assumption}
\par\begingroup
\begin{assumption}[Conditions for the fixed-point characterization]
\label{asm:opnorm_value_regularity}
Suppose the hypotheses of Definition~\ref{def:opnorm_spo} hold.
Assume also that the entries of $x_0$ and $w$ are i.i.d. within each
vector, and that the two vectors are independent. For the selected
matched solution, assume that Assumption~\ref{asm:opnorm_nonzero}
and $\norm{y-Ax^*}_2>0$ hold with high probability.
The scalar problem \eqref{eq:opnorm_scalar_saddle} has a saddle
$(\tau_*,\xi_*,\beta_*,\gamma_*)$ with a unique $\tau_*$ and
\begin{equation}
\label{eq:app_opnorm_active_saddle_conditions}
 \tau_*,\xi_*,\beta_*>0,\qquad
 \tau_*^2>\sigma_w^2,\qquad \beta_*>\rho\xi_*/\sqrt\delta.
\end{equation}
\end{assumption}
\par\endgroup

\par\begingroup
The nonzero-residual condition is used in
Theorem~\ref{thm:opnorm_amp_fixed_points}.
Section~\ref{subsec:opnorm_general_algorithm} derives an iteration
that also allows $y=Ax^*$.
\par\endgroup

We now present our main result as Theorem~\ref{thm:opnorm_amp_fixed_points}, which gives a set of
plausible fixed points based on the CGMT framework.
\begin{theorem}[CGMT-derived active-branch fixed points]
\label{thm:opnorm_amp_fixed_points}
Suppose Assumptions~\ref{asm:opnorm_nonzero},
\ref{asm:opnorm_ao_po_matching}, \ref{asm:opnorm_kkt_selection},
and \ref{asm:opnorm_value_regularity} hold.
Then, with high probability, the PO and AO KKT conditions
\eqref{eq:app_general_po_stationarity} and \eqref{eq:app_general_ao_stationarity} satisfy
the fixed-point system
\begin{align}
  v^*&=x^*+A^\top z^*, \label{eq:opnorm_fp_v}\\
  x^*&=\Gamma_*S_{\widehat\theta}(v^*), \label{eq:opnorm_fp_x}\\
  z^*&=y-Ax^*+b_*z^*. \label{eq:opnorm_fp_z}
\end{align}
Here $\widehat\theta>0$ and $b_*<1$ are scalars, and $\Gamma_*$ is
defined as
\[
  \Gamma_*:=
  1-\frac{\rho\norm{z^*}_2}{\norm{S_{\widehat\theta}(v^*)}_2}>0.
\]
Moreover, let $(\tau_*,\xi_*,\beta_*)$ be the scalar CGMT saddle variables from
\eqref{eq:opnorm_scalar_saddle}.
As $m,n\to\infty$, $\widehat\theta\xrightarrow{p}
\theta_*:=\lambda\tau_*/\beta_*$ and
\begin{equation}
\label{eq:opnorm_onsager_limit}
  b_*-\frac{\Gamma_*}{m}
  \#\{i:|v_i^*|>\widehat\theta\}\xrightarrow{p}0.
\end{equation}
Since $S_\theta(v)=\eta(v;\theta)$ for the LASSO
proximal map,
\[
  b_*-\frac{\Gamma_*}{\delta}
  \E\!\left[\eta'(X_0+\tau_*Z;\theta_*)\right]
  \xrightarrow{p}0.
\]
If one wants the fixed point to solve the robust LASSO with a specified regularization parameter $\lambda$, the threshold
$\widehat\theta$ also satisfies the calibration
\begin{equation}
\label{eq:opnorm_fp_calibration}
  \lambda
  =
  \widehat\theta(1-b_*)
  \frac{\norm{y-Ax^*}_2+\rho\norm{x^*}_2}
       {\norm{y-Ax^*}_2}.
\end{equation}
\end{theorem}

\emph{Proof sketch:}
Under Assumptions
\ref{asm:opnorm_ao_po_matching} and \ref{asm:opnorm_kkt_selection},
the AO and PO have the same solution $x^*$ and the same $\ell_1$
subgradient.  Subtracting their KKT equations cancels the common
$\ell_1$ and $\ell_2$ terms.  Since $u^*$ is a scalar multiple of
$y-Ax^*$, a suitable scaling of $u^*$ gives $z^*$ and the relations
\eqref{eq:opnorm_fp_v} and \eqref{eq:opnorm_fp_z}.
The PO equation then gives $x^*$ by soft-thresholding $v^*$ and
multiplying by $\Gamma_*$.  Taking norms gives the formula for
$\Gamma_*$.

The scalar AO analysis gives
$\widehat\theta\xrightarrow{p}\theta_*$.
Differentiating the scalar objective in $\beta$, with $\gamma=\beta$,
and applying the law of large numbers gives
\eqref{eq:opnorm_onsager_limit} and the stated expectation formula.
Finally, the definitions of $\widehat\theta$ and $b_*$ give
\eqref{eq:opnorm_fp_calibration}.
\hfill$\square$

We now state what Assumptions \ref{asm:opnorm_ao_po_matching} and \ref{asm:opnorm_kkt_selection} imply for the
effective channels.  Under the AO in \eqref{eq:opnorm_ao} and the PO in
\eqref{eq:opnorm_po}, the auxiliary Gaussian vectors $h$ and $g$
become the primal and residual channel noises in the fixed-point
description.

\begin{lemma}[AO channel interpretation]
\label{lem:opnorm_ao_channels}
Under the assumptions of Theorem~\ref{thm:opnorm_amp_fixed_points},
let $v^*,z^*$ be given by
\eqref{eq:opnorm_fp_v}--\eqref{eq:opnorm_fp_z}.
Then, the AO vectors $g,h$ satisfy
\begin{equation}
\label{eq:opnorm_primal_ao_channel}
 v^*=x_0-\widehat\tau h,
\end{equation}
and
\begin{equation}
\label{eq:opnorm_residual_ao_channel}
 \widehat k z^*=w-\widehat\sigma g.
\end{equation}
Here, as $m,n\to\infty$,
\[
 \widehat\tau\xrightarrow{p}\tau_*,\qquad
 \widehat\sigma\xrightarrow{p}\sigma_*,\qquad
 \widehat k\xrightarrow{p}1,
\]
where $\sigma_*:=\sqrt{\tau_*^2-\sigma_w^2}$. The proof is given in
Appendices~\ref{subsec:opnorm_general_fixed_points} and
\ref{subsec:opnorm_general_coefficient_limits}.
\end{lemma}

Algorithm~\ref{alg:opnorm_cgmt_amp} is obtained by replacing $b_*$
with its empirical approximation in \eqref{eq:opnorm_onsager_limit}
and successively substituting these fixed-point equations.
Given $(x^t,z^t)$, one
forms the channel $v^t=x^t+A^\top z^t$, applies the soft-thresholding
and radial shrinkage rule suggested by
\eqref{eq:opnorm_fp_x}, computes the empirical derivative average
$b_t$ suggested by the Onsager formula above, and then updates the
residual using the fixed-point recursion
\eqref{eq:opnorm_fp_z}.  The practical $\alpha$-rule
$\theta_t=\alpha\tau_t$ supplies the threshold in this substitution,
while the calibration formula \eqref{eq:opnorm_fp_calibration} explains
how to target a prescribed $\lambda$ when desired.
\begin{algorithm}[t]
\caption{CGMT-AMP for operator-norm robust LASSO}
\label{alg:opnorm_cgmt_amp}
\begin{algorithmic}[1]
\Require $A\in\R^{m\times n}$, $y\in\R^m$, $\rho\ge0$,
threshold parameter $\alpha>0$, tolerance $\varepsilon$
\State Set $\delta=m/n$, $x^0=0$, and $z^0=y$.
\For{$t=0,1,2,\ldots$}
  \State {Form the AMP channel and choose the threshold by the
  $\alpha$-rule}
  \Statex
  {
  \begin{align}
    \tau_t &= \frac{\norm{z^t}_2}{\sqrt m},
    &
    v^t &= x^t+A^\top z^t,
    &
    \theta_t &= \alpha\tau_t . \label{eq:opnorm_alg_channel}
  \end{align}
  }
  \State {Apply soft thresholding, radial shrinkage, and the
  Onsager coefficient}
  \Statex
  \[
  {
  \begin{gathered}
    s^t=S_{\theta_t}(v^t),\qquad
    \Gamma_t=
    \left(1-\frac{\rho\norm{z^t}_2}{\norm{s^t}_2}\right)_+,\\
    b_t=
    \frac{\Gamma_t}{m}\#\{i:|v_i^t|>\theta_t\},
  \end{gathered}
  }
  \]
  {with $\Gamma_t=b_t=0$ when $\norm{s^t}_2=0$.}
  \State {Update}
  \Statex
  {
  \begin{align}
    x^{t+1} &= \Gamma_t s^t,
    \label{eq:opnorm_alg_x}\\
    z^{t+1}
    &= y-Ax^{t+1}+b_tz^t . \label{eq:opnorm_alg_z}
  \end{align}
  }
  \If{$\norm{x^{t+1}-x^t}_2
  \le\varepsilon\max\{1,\norm{x^t}_2\}$}
    \State \textbf{break}
  \EndIf
\EndFor
\State \Return $x^{t+1}$
\end{algorithmic}
\end{algorithm}

\subsection{Damping}
\label{subsec:opnorm_damping}

Algorithm~\ref{alg:opnorm_cgmt_amp} is written in its undamped form.
In the finite-dimensional experiments we use standard AMP damping.  Let
$(\bar{x}^{t+1},\bar{z}^{t+1})$ denote the update produced by
\eqref{eq:opnorm_alg_x}--\eqref{eq:opnorm_alg_z}.  For a damping
parameter $\omega\in(0,1]$, replace the last update by
\begin{align}
  x^{t+1}&=(1-\omega)x^t+\omega\bar{x}^{t+1},\\
  z^{t+1}&=(1-\omega)z^t+\omega\bar{z}^{t+1}.
\end{align}
The case $\omega=1$ recovers the undamped recursion.  For any
$\omega>0$, damping does not change the fixed points: a damped fixed
point is also a fixed point of the undamped map, and conversely.

The $\alpha$-rule in Algorithm~\ref{alg:opnorm_cgmt_amp} is the
practical threshold rule used in the numerical implementation.  To
target a specified regularization parameter $\lambda$, one may instead
choose $\theta_t$ by a one-dimensional calibration.  For a trial
$\theta$ and $\tau_t>0$, set
\[
  \begin{gathered}
  s(\theta)=S_\theta(v^t),\qquad
  \Gamma(\theta)=
  \left(1-\frac{\rho\sqrt m\,\tau_t}{\norm{s(\theta)}_2}\right)_+,\\
  x(\theta)=\Gamma(\theta)s(\theta),
  \end{gathered}
\]
with $\Gamma(\theta)=0$ if $s(\theta)=0$,
and
\[
  b(\theta)=
  \frac{\Gamma(\theta)}{m}\#\{i:|v_i^t|>\theta\}.
\]
The calibrated threshold, when it exists, solves
\begin{equation}
\label{eq:opnorm_alg_calibration}
  \lambda
  =
  \theta
  \left(
  1-b(\theta)
  +\frac{\rho\norm{x(\theta)}_2}{\sqrt m\,\tau_t}
  \right).
\end{equation}

\par\begingroup
\subsection{General case}
\label{subsec:opnorm_general_algorithm}

Algorithm~\ref{alg:opnorm_cgmt_amp} uses the fixed-point equations
for $y\ne Ax^*$. Appendix~\ref{subsec:opnorm_continuous_iteration}
rewrites the optimality conditions for both nonzero and zero residuals
and constructs the following iteration.

We retain the threshold rule $\theta_t=\alpha\norm{z^t}_2/\sqrt m$
and the empirical Onsager term $b_t=\Gamma_t k_t/m$, where $k_t$
counts the coordinates surviving soft thresholding.
Algorithm~\ref{alg:opnorm_continuous_cgmt} also uses a cap $q_t$ on
the radial shrinkage factor $\Gamma_t$ and averages $q_t$ toward
$m/k_t$ to reduce abrupt changes.
The threshold parameter $\alpha$ and initial cap $q_0$ are inputs
to the algorithm. Section~\ref{subsec:opnorm_general_numerics}
specifies the choices used in the experiments.

\begin{algorithm}[t]

\caption{CGMT-derived iteration for the general case}
\label{alg:opnorm_continuous_cgmt}
\begin{algorithmic}[1]
\Require $A,y$, $\rho,\alpha>0$, $q_0\in(0,1]$,
averaging $\eta\in(0,1]$, damping $\omega\in(0,1]$,
tolerance $\varepsilon>0$, limit $T$
\State Set $x^0=0$ and $z^0=y$.
\For{$t=0,\ldots,T-1$}
  \State {Form the input and apply soft thresholding}
  \Statex
  \[
  \begin{aligned}
    v^t&=x^t+A^\top z^t,\qquad
    \theta_t=\frac{\alpha\norm{z^t}_2}{\sqrt m},\\
    s^t&=S_{\theta_t}(v^t),\qquad
    k_t=\#\{i:|v_i^t|>\theta_t\}.
  \end{aligned}
  \]
  \State {Apply the radial shrinkage factor $\Gamma_t$}\label{step:general_shrinkage}
  \Statex
  \begin{equation}
  \label{eq:app_continuous_signal_update}
  \begin{aligned}
    \Gamma_t&=\min\left\{
      \left(1-\frac{\rho\norm{z^t}_2}{\norm{s^t}_2}\right)_+,
      q_t\right\},\\
    \bar x^{t+1}&=\Gamma_t s^t,\qquad b_t=\frac{\Gamma_t k_t}{m}.
  \end{aligned}
  \end{equation}
  \Statex {with $\Gamma_t=0$ when $s^t=0$.}
  \State {Update $z$ using $\bar x^{t+1}$}\label{step:general_z_update}
  \Statex
  \begin{equation}
  \label{eq:app_continuous_residual_update}
    \bar z^{t+1}=y-A\bar x^{t+1}+b_tz^t.
  \end{equation}
  \State {Average the cap $q_t$ for the next iteration}\label{step:general_cap_update}
  \Statex
  \[
    q_{t+1}=(1-\eta)q_t+\eta\frac{m}{k_t}\qquad(k_t>0).
  \]
  \Statex {Set $q_{t+1}=q_t$ when $k_t=0$.}
  \If{$\norm{\bar x^{t+1}-x^t}_2
  \le\varepsilon\max\{1,\norm{x^t}_2\}$}
    \State \Return $x^t$ and convergence status.
  \EndIf
  \State {Apply damping}
  \Statex
  \[
  \begin{aligned}
    x^{t+1}&=(1-\omega)x^t+\omega\bar x^{t+1},\\
    z^{t+1}&=(1-\omega)z^t+\omega\bar z^{t+1}.
  \end{aligned}
  \]
\EndFor
\State \Return $x^T$ and iteration-limit status.
\end{algorithmic}
\end{algorithm}

At a fixed point with $k>0$, $q=m/k$ regardless of $\eta>0$.
For $z\ne0$, the fixed-point equations satisfy the optimality
conditions of \eqref{eq:opnorm_robust_lasso_equiv} at
$\lambda_{\mathrm{eff}}=\theta[1-b+\rho^2\Gamma/(1-\Gamma)]$.
\par\endgroup

\section{Numerical Experiments}
\label{sec:numerics}

\par\begingroup
We test the scalar prediction and compare the proposed algorithms
with convex solvers.
Sections~\ref{subsec:opnorm_scalar_prediction}--\ref{subsec:opnorm_algorithmic_comparison}
use Bernoulli--Gaussian signals with sparsity $0.1$,
$A_{ij}\sim\mathcal N(0,1/m)$, and $\sigma_w=0.05$.
Regularization choices are specified below.
\par\endgroup

\subsection{Scalar Prediction}
\label{subsec:opnorm_scalar_prediction}

We verify the scalar prediction of
Theorem~\ref{thm:opnorm_error_magnitude} for an isotropic attack that is feasible
under the operator-norm model.  For each value of $\rho$, we set the
attack radius equal to the estimator radius and generate
\[
  d=\rho\norm{x_0}_2\,\frac{g}{\norm{g}_2},
  \qquad g\sim\mathcal{N}(0,I_m),
\]
independently of $A,x_0,w$.  Then
$d=\Delta x_0$ for
$\Delta=d x_0^\top/\norm{x_0}_2^2$ and
$\norm{\Delta}_{\rm op}=\rho$.  Because this attack is isotropic in
measurement space, we compare the simulations to the scalar theorem
after absorbing the attack energy into the effective measurement-noise
level.  For the Bernoulli-Gaussian signal used here,
$\E[X_0^2]=0.1$, so we replace $\sigma_w^2$ in
\eqref{eq:opnorm_scalar_D} and
\eqref{eq:opnorm_predicted_mse} by
\[
  \sigma_{\rm eff}^2
  =
  \sigma_w^2+\frac{\rho^2\E[X_0^2]}{\delta}.
\]

\begin{figure}[t]
\centering
\includegraphics[width=1.0\columnwidth]{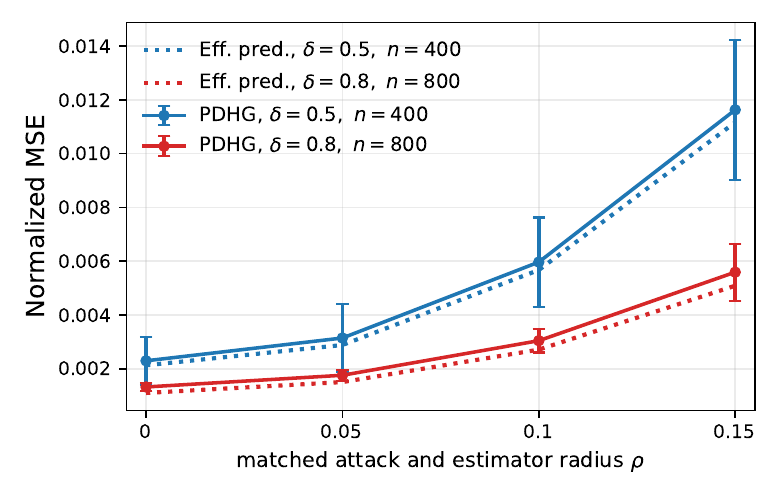}
\caption{Scalar-CGMT prediction check under an isotropic
model-feasible attack.  The data are
$y=Ax_0+d+w$ with
$d=\rho\norm{x_0}_2g/\norm{g}_2$,
$g\sim\mathcal{N}(0,I_m)$ independent of $A,x_0,w$, and the estimator
radius is matched to the attack radius at each value of $\rho$.
{The signal is Bernoulli-Gaussian with sparsity $0.1$,
$\sigma_w=0.05$, and $\lambda=0.05$.}
Dotted curves are the prediction of
Theorem~\ref{thm:opnorm_error_magnitude} obtained by solving the
scalar saddle with
$\sigma_{\rm eff}^2=\sigma_w^2+\rho^2\E[X_0^2]/\delta$; solid curves
with markers are PDHG empirical means over 20 independent
finite-dimensional trials, with one-standard-deviation error bars, for
$(\delta,n)=(0.5,400)$ and $(0.8,800)$.}
\label{fig:scalar_prediction_isotropic_attack}
\end{figure}

Figure~\ref{fig:scalar_prediction_isotropic_attack} shows that this
effective-noise correction captures the isotropic attack experiment:
the empirical PDHG curves remain close to the scalar predictions even
though the observations contain a model-feasible perturbation
$d\neq0$.

\subsection{\texorpdfstring{{Correlated Operator Perturbations}}{Correlated Operator Perturbations}}

We now test whether the robust objective improves recovery when the
data is generated from a worst case measurement operator,
$y=(A+\Delta)x_0+w$, while the estimators only receive the nominal
matrix $A$.  The perturbation in Table~\ref{tab:operator_attack_lasso}
is a rank-one, operator-correlated attack
\[
  \Delta
  =
  \rho\,
  \frac{Ax_0}{\norm{Ax_0}_2}\,
  \frac{x_0^\top}{\norm{x_0}_2},
  \qquad
  \norm{\Delta}_{\rm op}=\rho .
\]
Thus
$\Delta x_0=\rho\norm{x_0}_2\,Ax_0/\norm{Ax_0}_2$, so the
operator error reinforces the nominal measurement direction generated
by the true signal.  We compare ordinary LASSO with the robust
objective \eqref{eq:opnorm_robust_lasso_equiv}.  In the
``clean-selected'' row, a single value $\lambda=0.056$ is selected from
a clean-data LASSO pilot and then used for both estimators under
attack.  In the ``oracle'' rows, each method separately chooses the
best $\lambda$ for that attacked instance from the grid
$\{0.003,0.006,0.01,0.018,0.032,0.056,0.1,0.18,0.32\}$ using the
known planted signal $x_0$; this is not a deployable tuning rule, but a
diagnostic comparison that gives LASSO a favorable choice of
regularization parameter.

\begin{table}[!t]
\caption{{Recovery under a correlated measurement-operator
perturbation.  The data are generated as
$y=(A+\Delta)x_0+w$ with
$\Delta=\rho(Ax_0/\norm{Ax_0}_2)(x_0^\top/\norm{x_0}_2)$, while both
estimators use only the nominal matrix $A$.}}
\label{tab:operator_attack_lasso}
\begingroup
\centering
\scriptsize
\renewcommand{\arraystretch}{1.15}
\setlength{\tabcolsep}{2pt}
\begin{tabular}{l c c c c}
\hline
\hline
Tuning & $\rho$ & LASSO MSE & Robust MSE & Gain \\
\hline
Clean-selected & $0.9$ & $0.0688\pm0.0318$ & $0.0437\pm0.0181$ & $35.3\pm7.0\%$ \\
Oracle grid & $0.5$ & $0.00705\pm0.00298$ & $0.00606\pm0.00302$ & $15.6\pm8.2\%$ \\
Oracle grid & $0.9$ & $0.0340\pm0.0138$ & $0.0223\pm0.00827$ & $32.2\pm16.4\%$ \\
\hline
\hline
\end{tabular}
\par
\endgroup
\vspace{0.1em}
\caption{Solver comparison for the damped $\alpha$-rule AMP.
``Match''
means $|F_{\alpha{\rm AMP}}-F_{\rm FISTA}|/n\le10^{-5}$.  Iteration
counts are medians over $15$ instances for each $\rho$; Gap$/n$ is the
median value of $|F_{\alpha{\rm AMP}}-F_{\rm FISTA}|/n$.}
\label{tab:solver_comparison}
\begingroup
\centering
\small
\renewcommand{\arraystretch}{1.15}
\setlength{\tabcolsep}{3pt}
\begin{tabular}{c c c l c}
\hline
\hline
$\rho$ & Match & Gap$/n$ & Solver & Iters \\
\hline
$0.2$ & $15/15$ & $7.28\mathrm{e}{-11}$ & $\alpha$-AMP & $58$ \\
      &         &                         & FISTA        & $236$ \\
      &         &                         & PDHG         & $128$ \\
\hline
$0.5$ & $15/15$ & $3.09\mathrm{e}{-10}$ & $\alpha$-AMP & $35$ \\
      &         &                         & FISTA        & $183$ \\
      &         &                         & PDHG         & $61$ \\
\hline
$1.0$ & $15/15$ & $3.54\mathrm{e}{-9}$ & $\alpha$-AMP & $13$ \\
      &         &                        & FISTA        & $276$ \\
      &         &                        & PDHG         & $61$ \\
\hline
\hline
\end{tabular}
\par
\endgroup
\vspace{-1.2em}
\end{table}

Table~\ref{tab:operator_attack_lasso} shows that, for this
operator-correlated perturbation, the robust objective can outperform
ordinary LASSO even when LASSO is allowed oracle instance-wise tuning.
{Each MSE entry reports empirical mean $\pm$ sample standard
deviation over ten independent trials.  The gain column reports the
empirical mean $\pm$ sample standard deviation of the per-trial relative
improvement
$(\mathrm{MSE}_{\rm LASSO}-\mathrm{MSE}_{\rm robust})/
\mathrm{MSE}_{\rm LASSO}$; the robust estimator has lower MSE than
LASSO in all ten trials for each displayed setting.}

\subsection{Algorithmic Comparison}
\label{subsec:opnorm_algorithmic_comparison}

\par\begingroup
We fix $\delta=0.7$ and use a damped
$\alpha$-rule implementation of Algorithm~\ref{alg:opnorm_cgmt_amp},
with threshold $\theta_t=\alpha_\rho\tau_t$ and damping parameter
$\omega=0.8$; the $\alpha_\rho$ values are chosen by a short pilot calibration
so that the implied regularization level is close to $0.05$.  We also
report the corresponding undamped run, obtained by setting $\omega=1$
in the update of Section~\ref{subsec:opnorm_damping}.
\par\endgroup

We next generate data
$y=Ax_0+d+w$ with $\norm{d}_2=\rho\norm{x_0}_2$, where $d$
is the observable operator error $\Delta x_0$.  Each such $d$ is
feasible under the constraint $\norm{\Delta}_{\rm op}\le\rho$ by taking
$\Delta=d x_0^\top/\norm{x_0}_2^2$.  We use three directions for $d$:
dense random perturbations
$d=\rho\norm{x_0}_2u/\norm{u}_2$ with $u\sim\mathcal N(0,I_m)$,
measurement outliers where $d$ is supported on $5\%$ of the measurement
coordinates and then normalized to $\rho\norm{x_0}_2$, and sparse
decoys $d=\rho\norm{x_0}_2Av/\norm{Av}_2$, where $v$ is a false sparse
vector with support disjoint from that of $x_0$.
We compare
an $\alpha$-rule variant of Algorithm~\ref{alg:opnorm_cgmt_amp} against
FISTA and PDHG applied to \eqref{eq:opnorm_robust_lasso_equiv}.  For a
fair comparison, FISTA and PDHG are run at the implied
$\lambda_{\rm eff}$ returned by the AMP fixed point.  {The
final comparison is split across two tables: Table~\ref{tab:solver_comparison}
reports the damped $\alpha$-rule AMP results, and
Table~\ref{tab:solver_comparison_undamped} reports the corresponding
undamped run.  Both tables aggregate $3$ perturbation modes and $5$
seeds for each value of $\rho$, with $n=300$.}
In our implementation, the median wall-clock time per iteration of
Algorithm~\ref{alg:opnorm_cgmt_amp} was approximately half that of
both PDHG and FISTA.

\begin{table}[!t]
\caption{Undamped version of Table~\ref{tab:solver_comparison}.  The
FISTA and PDHG rows are run at the implied $\lambda_{\rm eff}$ from the
undamped $\alpha$-AMP fixed point; only the AMP damping is changed.}
\label{tab:solver_comparison_undamped}
\centering
\small
\renewcommand{\arraystretch}{1.15}
\setlength{\tabcolsep}{3pt}
\begin{tabular}{c c c l c}
\hline
\hline
$\rho$ & Match & Gap$/n$ & Solver & Iters \\
\hline
$0.2$ & $15/15$ & $8.53\mathrm{e}{-11}$ & $\alpha$-AMP & $61$ \\
      &         &                         & FISTA        & $235$ \\
      &         &                         & PDHG         & $128$ \\
\hline
$0.5$ & $14/15$ & $4.38\mathrm{e}{-10}$ & $\alpha$-AMP & $37$ \\
      &         &                        & FISTA        & $185$ \\
      &         &                        & PDHG         & $61$ \\
\hline
$1.0$ & $15/15$ & $3.54\mathrm{e}{-9}$ & $\alpha$-AMP & $10$ \\
      &         &                        & FISTA        & $284$ \\
      &         &                        & PDHG         & $61$ \\
\hline
\hline
\end{tabular}
\end{table}

\begin{figure}[!t]
\centering
\includegraphics[width=0.82\columnwidth]{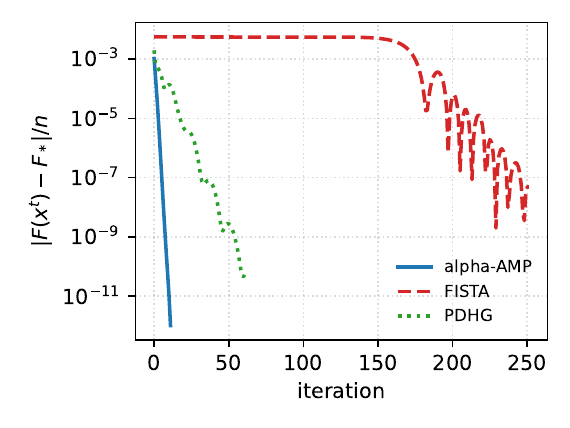}\\[-0.45em]
\includegraphics[width=0.82\columnwidth]{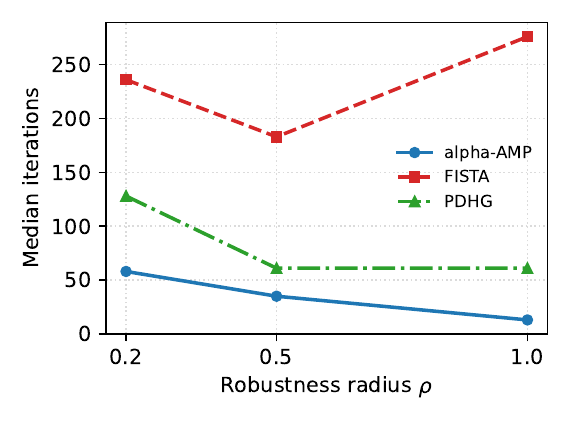}
\caption{Top: normalized objective gap for one representative
dense-perturbation instance with $\rho=1$.  Bottom: median iteration
counts over the solver-comparison grid.}
\label{fig:numerical_convergence}
\end{figure}

\par\begingroup
\subsection{General-case algorithm}
\label{subsec:opnorm_general_numerics}

We compare Algorithm~\ref{alg:opnorm_continuous_cgmt} with
PDHG~\cite{chambolle2011first} and ADMM~\cite{boyd2011admm} on one
instance for each $n\in\{400,1000\}$, with $m=n/2$.
We generate $y=Ax_0+w$, where $A_{ij}\sim\mathcal N(0,1/m)$,
$x_{0,i}\sim\operatorname{Bernoulli}(0.05)\mathcal N(0,1)$, and
$w_i\sim\mathcal N(0,0.02^2)$ independently, and set
$\rho=0.5$.
We choose $\alpha=\lambda/\beta_*$ from the scalar AO at nominal
$\lambda=0.01$, and set $q_0=1$, $\eta=0.21$, and $\omega=0.5$.
We then compare all methods at the $\lambda_{\mathrm{eff}}$ implied
by Algorithm~\ref{alg:opnorm_continuous_cgmt}'s converged fixed point.
Both reference solutions at these values satisfy
$y=Ax_{\mathrm{ref}}$ to numerical precision.
ADMM uses penalty $1$.

All methods start at $x=0$ and stop when
$[F(x)-L_{\mathrm{ref}}]/\max\{1,F(x_{\mathrm{ref}})\}\le10^{-8}$,
or after 5,000 updates.
Here $F$ is the objective in \eqref{eq:opnorm_robust_lasso_equiv}
and $L_{\mathrm{ref}}$ is a feasible dual value from an independent
convex reference solution.
Table~\ref{tab:opnorm_general_solver_comparison} reports iterations
and median wall-clock times over five repeated solves of each instance,
after one warm-up, using one thread.
Times include setup and updates, including the scalar calculation for
Algorithm~\ref{alg:opnorm_continuous_cgmt}, and exclude external accuracy checks.
These are fresh solves after $\lambda_{\mathrm{eff}}$ is fixed;
the preliminary solve used to select it is excluded.

\begin{table}[H]

\centering
\small
\setlength{\tabcolsep}{4pt}
\caption{Iterations and wall-clock time to reach the common
accuracy target on two instances with $y=Ax_{\mathrm{ref}}$.
All methods use the same $\lambda_{\mathrm{eff}}$.}
\label{tab:opnorm_general_solver_comparison}
\begin{tabular}{c c l r r}
\hline
$n$ & $\lambda_{\mathrm{eff}}$ & Solver & Iters & Time (ms) \\
\hline
400 & 0.009929 & Algorithm~\ref{alg:opnorm_continuous_cgmt} & 134 & 6.55 \\
    &          & PDHG & 255 & 8.05 \\
    &          & ADMM & 162 & 7.20 \\
\hline
1000 & 0.008723 & Algorithm~\ref{alg:opnorm_continuous_cgmt} & 138 & 9.38 \\
     &          & PDHG & 271 & 25.42 \\
     &          & ADMM & 179 & 25.86 \\
\hline
\end{tabular}
\end{table}

Algorithm~\ref{alg:opnorm_continuous_cgmt} reaches the common accuracy
in fewer iterations than PDHG and ADMM in these two examples.
Its runtime is comparable to ADMM at $n=400$ and lower than both
solvers at $n=1000$.
Algorithm~\ref{alg:opnorm_cgmt_amp}, with $\alpha=\lambda/\beta_*$ and
$\omega=0.5$, did not reach the objective-accuracy target within 5,000
updates on either instance.

\clubpenalty=10000
We now compare Algorithms~\ref{alg:opnorm_cgmt_amp}
and~\ref{alg:opnorm_continuous_cgmt} in the nonzero-residual case,
$y\ne Ax_{\mathrm{ref}}$.
We use $\delta=0.8$, $\rho=0.15$, and $\sigma_w=0.2$, keeping
the same signal law and dimensions $n$.
Both algorithms use the same $\alpha$, selected from the scalar
problem at nominal $\lambda=0.05$, and $\omega=0.5$.
Algorithm~\ref{alg:opnorm_continuous_cgmt} also uses $q_0=1$
and $\eta=0.21$.
The two algorithms give the same $\lambda_{\mathrm{eff}}$ in these
instances; all methods are compared at this value.
Table~\ref{tab:opnorm_nonzero_solver_comparison} uses the same accuracy
criterion and timing protocol.

\begin{table}[H]

\centering
\small
\setlength{\tabcolsep}{4pt}
\caption{Iterations and wall-clock time on two instances
with $y\ne Ax_{\mathrm{ref}}$. All methods use the same
$\lambda_{\mathrm{eff}}$ and objective-accuracy target.}
\label{tab:opnorm_nonzero_solver_comparison}
\begin{tabular}{c c l r r}
\hline
$n$ & $\lambda_{\mathrm{eff}}$ & Solver & Iters & Time (ms) \\
\hline
400 & 0.044123 & Algorithm~\ref{alg:opnorm_cgmt_amp} & 67 & 4.30 \\
    &          & Algorithm~\ref{alg:opnorm_continuous_cgmt} & 67 & 4.27 \\
    &          & PDHG & 172 & 8.26 \\
    &          & ADMM & 240 & 15.97 \\
\hline
1000 & 0.047338 & Algorithm~\ref{alg:opnorm_cgmt_amp} & 74 & 6.48 \\
     &          & Algorithm~\ref{alg:opnorm_continuous_cgmt} & 74 & 6.26 \\
     &          & PDHG & 205 & 39.28 \\
     &          & ADMM & 284 & 79.91 \\
\hline
\end{tabular}
\end{table}

The cap $q_t$ is inactive throughout these two nonzero-residual runs,
so Algorithms~\ref{alg:opnorm_cgmt_amp} and~\ref{alg:opnorm_continuous_cgmt}
have identical vector iterates and iteration counts.

\par\endgroup

\section{Future Directions and Conclusions}
\label{sec:f}
We introduced an operator-norm robust LASSO estimator, reduced it to a
CGMT primary and auxiliary optimization, and extracted both a scalar
prediction for the error magnitude and a finite-dimensional AMP-style
algorithm.  The numerical results suggest
that the scalar AO contains useful algorithmic information beyond the
usual performance prediction. The main future directions are to make the
algorithmic analysis rigorous, and characterize when the resulting AMP dynamics are
stable without damping. Another direction is to extend the presented algorithm to non-Gaussian matrices.

\par\begingroup
\begin{samepage}
\smallskip
\noindent\textbf{AI disclosure.}
We used OpenAI Codex to assist with developing and running numerical
simulations, reviewing and refining mathematical derivations and proofs,
including those in Appendices~\ref{app:opnorm_scalar_derivation}
and~\ref{app:opnorm_zero_residual_extension}, and editing the manuscript.
The authors remain responsible for the content of the paper.
\par\end{samepage}
\par\endgroup

\onecolumn
\appendices
\section{Derivation of the Scalar AO}
\label{app:opnorm_scalar_derivation}

We prove Theorem~\ref{thm:opnorm_error_magnitude} in four steps,
adapting
\cite[Appendix~A, Lemmas~7--9]{thrampoulidis2018mestimators}
to the two norm terms in the robust objective.  First,
Appendix~\ref{subsec:opnorm_bounded_domains} restricts the optimization
domains to compact sets.
Second, Appendix~\ref{subsec:opnorm_four_scalars} obtains the scalar objective
\eqref{eq:app_finite_envelope}.  Third,
Appendix~\ref{subsec:opnorm_scalar_limit} establishes uniform convergence
of the scalar objective and of its maximum over $(\beta,\gamma)$.
Finally, Appendix~\ref{subsec:opnorm_cost_transfer}
establishes a cost gap and transfers it to the PO using the CGMT.
Throughout, $\delta_n=m/n$, and we use the independence of $A$ and
$(x_0,w)$ specified in Problem~\ref{prob:opnorm_robust_lasso}.

\par\begingroup
\noindent\textbf{Notation and AO reduction.}
We summarize the different notations used in this Appendix here. For sufficiently large fixed bounds $K,B$, let
\[
\mathcal X_K=\{x:\norm x_2\le K\sqrt n\},
\qquad e=x-x_0,\qquad G=\sqrt m A.
\]
The PO \eqref{eq:app_bounded_po}, AO \eqref{eq:app_ao_full},
and AO restricted to a closed set $\mathcal S\subseteq\mathcal X_K$,
all divided by $n$, are
\[
\begin{aligned}
\text{PO:}\quad \Phi_n
&=\frac1n\min_{x_0+e\in\mathcal X_K}\max_{\norm u_2\le B\sqrt m}
\left\{\frac{u^\top Ge}{\sqrt m}+\psi_B(e,u)\right\},\\
\text{AO:}\quad \phi_n
&=\frac1n\min_{x_0+e\in\mathcal X_K}\max_{\norm u_2\le B\sqrt m}
\left\{\frac{\norm e_2g^\top u+\norm u_2h^\top e}{\sqrt m}+\psi_B(e,u)\right\},\\
\text{Restricted AO:}\quad \phi_n^{\mathcal S}
&=\frac1n\min_{x_0+e\in\mathcal S}\max_{\norm u_2\le B\sqrt m}
\left\{\frac{\norm e_2g^\top u+\norm u_2h^\top e}{\sqrt m}+\psi_B(e,u)\right\}.
\end{aligned}
\]
Here $\psi_B$ is the common remainder in \eqref{eq:app_po_remainder},
and $g\in\R^m$, $h\in\R^n$ are independent standard Gaussian vectors,
independent of $(x_0,w)$.
Maximizing over the direction of $u$ and replacing the Gaussian norms by their limiting values
gives the following AO (Appendix~\ref{subsec:opnorm_bounded_domains},
\eqref{eq:app_ao_direction}--\eqref{eq:app_ao_uniform_replacement}), with
\[
\beta=\frac{\norm u_2}{\sqrt m},\qquad
\gamma=\frac\alpha{\sqrt m},\qquad
\mathcal C_B=\{(\beta,\gamma):0\le\beta\le\gamma\le B\}:
\]
\[
\phi_n
=\min_{x\in\mathcal X_K}\max_{(\beta,\gamma)\in\mathcal C_B}
\underbrace{\left\{
\delta_n\beta\sqrt{\sigma_w^2+\frac{\norm{x-x_0}_2^2}{m}}
+\frac\beta n h^\top(x-x_0)
+\rho\gamma\sqrt{\delta_n}\frac{\norm x_2}{\sqrt n}
-\frac{\delta_n\gamma^2}{2}+\frac\lambda n\norm x_1
\right\}}_{f_n(x;\beta,\gamma)}+o_p(1).
\]
Introducing $\theta=(\tau,\xi)>0$ and writing
$t=(\theta,\beta,\gamma)$, the quadratic representations
\eqref{eq:app_tau_quadratic_representation}--\eqref{eq:app_ln}
in Appendix~\ref{subsec:opnorm_four_scalars} give
\[
f_n(x;\beta,\gamma)
=\inf_{\theta>0}
\underbrace{\left\{R_n(t)+\frac1n\sum_{i=1}^n
\ell_n^{x_{0,i},-h_i}(x_i;t)\right\}}_{\mathcal L_n(x;t)}.
\]
Here $\ell_n^{a,z}$ is the coordinate objective in
\eqref{eq:app_coordinate_parameter_expansion}, and $R_n$ contains
the terms outside the sum, given in \eqref{eq:app_explicit_scalar_terms}.
Removing the bound on $x$ and interchanging the min and max order then gives
\eqref{eq:app_scalarized_ao}:
\[
\begin{aligned}
\phi_n
&=\inf_{\theta>0}\max_{(\beta,\gamma)\in\mathcal C_B}
\underbrace{\min_{x\in\R^n}\mathcal L_n(x;t)}_{D_{\rho,n}(t)}+o_p(1)\\
&=\inf_{\theta>0}
\underbrace{\max_{(\beta,\gamma)\in\mathcal C_B}D_{\rho,n}(t)}
_{\overline D_{\rho,n}^{B}(\theta)}+o_p(1).
\end{aligned}
\]
We use $\mathcal T_2\subset(0,\infty)^2$ and
$\mathcal T_4\subset\{t:\tau,\xi>0,\ 0\le\beta\le\gamma\}$
for compact sets of $\theta$ and $t$, respectively.
On these sets, the scalar objectives converge uniformly, taking $B$
sufficiently large for the chosen sets
(Appendix~\ref{subsec:opnorm_scalar_limit},
\eqref{eq:app_uniform_scalar} and \eqref{eq:app_uniform_maximized_scalar}) gives,
\[
D_{\rho,n}(t)\xrightarrow{p}D_\rho(t),\qquad
\overline D_{\rho,n}^{B}(\theta)\xrightarrow{p}
\underbrace{\max_{0\le\beta\le\gamma}D_\rho(\theta,\beta,\gamma)}
_{\overline D_\rho(\theta)},\qquad
\phi_n\xrightarrow{p}\mathsf{SPO}_\rho
=\min_{\theta>0}\overline D_\rho(\theta).
\]
Finally, Appendix~\ref{subsec:opnorm_cost_transfer} uses the bounds
\eqref{eq:app_ao_value_upper_bound} and \eqref{eq:app_restricted_cost_bound}
to compare $\phi_n$ with $\phi_n^{\mathcal S}$ for vectors whose error is
away from the prediction, and applies the CGMT to locate the PO optimizer.
\par\endgroup

\subsection{Bounded domains and Gaussian norm concentration}
\label{subsec:opnorm_bounded_domains}
\noindent\textbf{Restriction to bounded domains.}
Let $F_\rho(x)$ denote the objective in
\eqref{eq:opnorm_robust_lasso_equiv}.  Since $x=0$ is a feasible choice, the minimum
$F_\rho(\hat x_\rho)$ is at most $F_\rho(0)$.  Hence
\begin{equation}
\label{eq:app_optimizer_objective_bound}
 \frac{\rho^2}{2}\norm{\hat x_\rho}_2^2
 \le F_\rho(\hat x_\rho)
 \le F_\rho(0)=\frac12\norm y_2^2.
\end{equation}
Thus $\norm{\hat x_\rho}_2\le\norm y_2/\rho$.
By the second-moment assumptions in Definition~\ref{def:opnorm_spo},
$\norm y_2/\sqrt n$ is bounded by a fixed constant with high probability.  Thus we can choose a fixed $K$ large enough that
the optimizer lies in
$\mathcal X_K:=\{x:\norm x_2\le K\sqrt n\}$.
For each fixed $x\in\mathcal X_K$, maximizing first over $u$ and
then over $\alpha$ in the PO \eqref{eq:opnorm_po} gives
\begin{equation}
\label{eq:app_dual_domain_bound}
 \alpha=\norm{y-Ax}_2+\rho\norm x_2
 \le\norm y_2+(\norm A_{\rm op}+\rho)K\sqrt n.
\end{equation}
Since $\norm A_{\rm op}\le 2+\sqrt{n/m}$ with high probability
\cite[Corollary~5.35]{vershynin2012random} and $m/n\to\delta>0$,
a sufficiently large fixed $B$ gives $\alpha\le B\sqrt m$
uniformly on $\mathcal X_K$.  Thus these restrictions leave the
PO value unchanged with high probability.

\noindent\textbf{Simplifying the PO.}
We now write the bounded PO in the form required by
Theorem~\ref{thm:cgmt}, as in
\cite[Appendix~A.4--A.5]{thrampoulidis2018mestimators}.
Recall that $e=x-x_0$ and $G=\sqrt m A$.
For fixed $e$ and $u$, we maximize only over $\alpha$ in
\eqref{eq:opnorm_po}.  The bounded PO, divided by $n$, becomes
\begin{equation}
\label{eq:app_bounded_po}
\Phi_n
=\min_{x_0+e\in\mathcal X_K}\max_{\norm u_2\le B\sqrt m}
\left\{\frac{1}{n\sqrt m}u^\top Ge+\frac1n\psi_B(e,u)\right\},
\end{equation}
where
\begin{equation}
\label{eq:app_po_remainder}
\psi_B(e,u)
:=-u^\top w+\lambda\norm{x_0+e}_1
+\max_{\norm u_2\le\alpha\le B\sqrt m}
\left\{\rho\alpha\norm{x_0+e}_2-\frac{\alpha^2}{2}\right\}.
\end{equation}
The matrix $G$ appears only in the bilinear term.
The function $\psi_B$ is continuous. For fixed $u$, it is convex in $e$,
since each expression maximized over $\alpha$ is convex in $e$.
For fixed $e$, the PO objective before maximizing over $\alpha$ is
affine in $u$ and linear minus quadratic in $\alpha$, with no mixed
$u$--$\alpha$ term. It is therefore jointly concave in $(u,\alpha)$.
Since $\norm u_2\le\alpha\le B\sqrt m$ defines a convex set,
maximizing over $\alpha$ gives a concave function $\psi_B(e,\cdot)$.
Conditional on $(x_0,w)$, the two optimization domains are compact
and convex, and $G$ has independent standard normal entries.
Thus the CGMT applies to \eqref{eq:app_bounded_po}.

\smallskip
\noindent\textbf{Constructing the corresponding AO.}
The CGMT replaces $u^\top Ge$ with
$\norm e_2g^\top u+\norm u_2h^\top e$.
Writing out $\psi_B$ gives the normalized AO
\begin{equation}
\label{eq:app_ao_full}
\phi_n
=\min_{x_0+e\in\mathcal X_K}\;
\max_{\norm u_2\le\alpha\le B\sqrt m}
\left\{
\frac{\norm e_2}{n\sqrt m}g^\top u
+\frac{\norm u_2}{n\sqrt m}h^\top e-\frac1n u^\top w
+\frac{\rho\alpha}{n}\norm{x_0+e}_2
-\frac{\alpha^2}{2n}+\frac\lambda n\norm{x_0+e}_1
\right\}.
\end{equation}
Set $\beta=\norm u_2/\sqrt m$ and $\gamma=\alpha/\sqrt m$, and let
$\mathcal C_B:=\{(\beta,\gamma):0\le\beta\le\gamma\le B\}$.
Maximizing over the direction of $u$ gives
\begin{equation}
\label{eq:app_ao_direction}
\phi_n
=\min_{x\in\mathcal X_K}\max_{(\beta,\gamma)\in\mathcal C_B}
\left\{
\frac{\delta_n\beta}{\sqrt m}
\left\|\frac{\norm{x-x_0}_2}{\sqrt m}g-w\right\|_2
+\frac\beta n h^\top(x-x_0)
+\rho\gamma\sqrt{\delta_n}\frac{\norm x_2}{\sqrt n}
-\frac{\delta_n\gamma^2}{2}+\frac\lambda n\norm x_1
\right\}.
\end{equation}

\smallskip
\noindent\textbf{Uniform concentration of Gaussian norms.}
We first replace the Gaussian norm uniformly.  For every fixed
$Q<\infty$,
\begin{equation}
\label{eq:app_squared_norm_concentration}
\sup_{0\le q\le Q}
\left|\frac{\norm{qg-w}_2^2}{m}-(q^2+\sigma_w^2)\right|
\le Q^2\left|\frac{\norm g_2^2}{m}-1\right|
+2Q\frac{|g^\top w|}{m}
+\left|\frac{\norm w_2^2}{m}-\sigma_w^2\right|
\xrightarrow{p}0.
\end{equation}
Consequently,
\begin{equation}
\label{eq:app_uniform_norm}
\sup_{0\le q\le Q}
\left|\frac{\norm{qg-w}_2}{\sqrt m}
-\sqrt{q^2+\sigma_w^2}\right|\xrightarrow{p}0.
\end{equation}
Since $\norm{x_0}_2/\sqrt n$ is bounded with high probability, this applies uniformly to $q=\norm{x-x_0}_2/\sqrt m$ on
$\mathcal X_K$.  Define
\begin{equation}
\label{eq:app_concentrated_ao}
f_n(x;\beta,\gamma)
:=\delta_n\beta
\sqrt{\sigma_w^2+\frac{\norm{x-x_0}_2^2}{m}}
+\frac\beta n h^\top(x-x_0)
+\rho\gamma\sqrt{\delta_n}\frac{\norm x_2}{\sqrt n}
-\frac{\delta_n\gamma^2}{2}+\frac\lambda n\norm x_1.
\end{equation}
Then
\begin{equation}
\label{eq:app_ao_uniform_replacement}
\phi_n
=\min_{x\in\mathcal X_K}\max_{(\beta,\gamma)\in\mathcal C_B}
f_n(x;\beta,\gamma)+o_p(1).
\end{equation}

\subsection{Reduction to four scalars}
\label{subsec:opnorm_four_scalars}

To minimize over $x$ coordinatewise, we first show that the constraint
$x\in\mathcal X_K$ can be removed from
\eqref{eq:app_ao_uniform_replacement}. We then introduce $\tau,\xi$
to rewrite the norm terms and obtain an optimization over four scalars.

\smallskip
\noindent\textbf{Removing the bound on $x$.}
For $B\ge1$, choosing $(\beta,\gamma)=(0,1)$ gives
\begin{equation}
\label{eq:app_unrestricted_norm_bound}
\max_{(\beta,\gamma)\in\mathcal C_B}f_n(x;\beta,\gamma)
\ge \rho\sqrt{\delta_n}\frac{\norm x_2}{\sqrt n}
-\frac{\delta_n}{2}.
\end{equation}
At $x=0$, maximizing the remaining quadratic gives
\begin{equation}
\label{eq:app_zero_comparison_bound}
\max_{(\beta,\gamma)\in\mathcal C_B}f_n(0;\beta,\gamma)
\le\frac{1}{2\delta_n}
\left[\delta_n\sqrt{\sigma_w^2+\frac{\norm{x_0}_2^2}{m}}
-\frac{h^\top x_0}{n}\right]_+^2
\xrightarrow{p}\frac{\delta\sigma_w^2+\E[X_0^2]}{2},
\end{equation}
since $h^\top x_0/n\xrightarrow{p}0$ and
$\norm{x_0}_2^2/n\xrightarrow{p}\E[X_0^2]$.
For a sufficiently large fixed $K$, the lower bound in
\eqref{eq:app_unrestricted_norm_bound} exceeds the value at $x=0$
whenever $\norm x_2>K\sqrt n$, with high probability uniformly in $B\ge1$.
Such vectors cannot minimize, so removing $x\in\mathcal X_K$ from
\eqref{eq:app_ao_uniform_replacement} leaves the minimum unchanged.
Choose $K$ and then $B$ large enough to also satisfy the PO bounds
in Appendix~\ref{subsec:opnorm_bounded_domains}.

\smallskip
\noindent\textbf{Quadratic representations of norm terms.}
We use $a=\inf_{t>0}\{a^2/(2t)+t/2\}$, for $a\ge0$,\footnote{For $a>0$, choose $t=a$. For $a=0$, approach the infimum as $t\downarrow0$.} to
rewrite the two square-root terms in
\eqref{eq:app_concentrated_ao}. Introducing $\tau>0$ gives the
following representation, with minimizing choice $\tau=\tau_x$:
\begin{equation}
\label{eq:app_tau_quadratic_representation}
\delta_n\beta\sqrt{\sigma_w^2+\frac{\norm{x-x_0}_2^2}{m}}
=\inf_{\tau>0}\left\{
\frac{\delta_n\beta\sigma_w^2}{2\tau}
+\frac{\beta\norm{x-x_0}_2^2}{2n\tau}
+\frac{\delta_n\beta\tau}{2}\right\},
\qquad \tau_x:=\sqrt{\sigma_w^2+\frac{\norm{x-x_0}_2^2}{m}}.
\end{equation}
Similarly, introducing $\xi>0$ gives, with minimizing choice $\xi=\xi_x$,
\begin{equation}
\label{eq:app_xi_quadratic_representation}
\rho\gamma\sqrt{\delta_n}\frac{\norm x_2}{\sqrt n}
=\inf_{\xi>0}\left\{
\frac{\rho\gamma\sqrt{\delta_n}}{2\xi n}\norm x_2^2
+\frac{\rho\gamma\sqrt{\delta_n}}{2}\xi\right\},
\qquad \xi_x:=\frac{\norm x_2}{\sqrt n}.
\end{equation}
The squared norms satisfy
$\norm{x-x_0}_2^2=\sum_i(x_i-x_{0,i})^2$ and
$\norm x_2^2=\sum_i x_i^2$.  Substituting these expressions gives
\begin{equation}
\label{eq:app_ao_tau_xi}
f_n(x;\beta,\gamma)
=\inf_{\tau>0,\xi>0}\mathcal L_n(x;\tau,\xi,\beta,\gamma),
\end{equation}
where
\begin{equation}
\label{eq:app_ln}
\mathcal L_n
=\frac{\delta_n\beta\sigma_w^2}{2\tau}
+\frac{\delta_n\beta\tau}{2}
-\frac{\delta_n\gamma^2}{2}
+\frac{\rho\gamma\sqrt{\delta_n}}{2}\xi
+\frac1n\sum_{i=1}^n
\left[\frac\beta{2\tau}(x_i-x_{0,i})^2
+\beta h_i(x_i-x_{0,i})
+\frac{\rho\gamma\sqrt{\delta_n}}{2\xi}x_i^2
+\lambda|x_i|\right].
\end{equation}
\smallskip
\noindent\textbf{Deriving the empirical scalar objective.}
The function $\mathcal L_n$ is jointly convex in $(x,\tau,\xi)$
and concave in $(\beta,\gamma)$.  For fixed positive $\tau,\xi$,
the unrestricted minimization over $x$ separates coordinatewise.
Completing the square gives
\begin{equation}
\label{eq:app_coordinate_square_completion}
\frac\beta{2\tau}(x_i-x_{0,i})^2
+\beta h_i(x_i-x_{0,i})
=\frac\beta{2\tau}(x_i-x_{0,i}+\tau h_i)^2
-\frac{\beta\tau}{2}h_i^2.
\end{equation}
Define the empirical scalar objective by
\begin{equation}
\label{eq:app_finite_scalar}
D_{\rho,n}(\tau,\xi,\beta,\gamma)
:=\min_{x\in\R^n}\mathcal L_n(x;\tau,\xi,\beta,\gamma)
\end{equation}
This gives a random function of four scalars:
\begin{equation}
\label{eq:app_finite_envelope}
D_{\rho,n}
=\frac{\delta_n\beta\sigma_w^2}{2\tau}
+\frac{\delta_n\beta\tau}{2}
-\frac{\delta_n\gamma^2}{2}
+\frac{\rho\gamma\sqrt{\delta_n}}{2}\xi
-\frac{\beta\tau}{2n}\norm h_2^2
+\frac1n\sum_{i=1}^n\min_{x\in\R}\left\{
\frac\beta{2\tau}(x-x_{0,i}+\tau h_i)^2
+\frac{\rho\gamma\sqrt{\delta_n}}{2\xi}x^2+\lambda|x|
\right\}.
\end{equation}

The values $\tau_x,\xi_x$ in
\eqref{eq:app_tau_quadratic_representation}--\eqref{eq:app_xi_quadratic_representation}
do not depend on $(\beta,\gamma)$.
Using the quadratic representations and interchanging the minimization over $x$ with
the maximization over $(\beta,\gamma)$ gives the scalarized AO:
\begin{equation}
\label{eq:app_scalarized_ao}
\phi_n
=\inf_{\tau>0,\,\xi>0}\;
\max_{0\le\beta\le\gamma\le B}
D_{\rho,n}(\tau,\xi,\beta,\gamma)+o_p(1).
\end{equation}
The interchange uses the convexity--concavity of $\mathcal L_n$
and compactness of $\mathcal C_B$; the relation to the bounded AO
follows from \eqref{eq:app_ao_uniform_replacement} and the bound on $x$
above. The next subsection establishes the scalar convergence needed
for the CGMT comparison in Appendix~\ref{subsec:opnorm_cost_transfer}.

\subsection{Scalar limits and uniform convergence}
\label{subsec:opnorm_scalar_limit}
We first establish pointwise convergence
$D_{\rho,n}\xrightarrow{p}D_\rho$, then strengthen this to uniform convergence on compact
sets. This controls the error as the parameters vary and allows us
to pass to the limit in the maximization over $(\beta,\gamma)$
on a bounded set. Appendix~\ref{subsec:opnorm_cost_transfer} uses this
convergence to compare the full and restricted AO costs, and applies
the CGMT to conclude the proof.

\smallskip
\noindent\textbf{Limit of the scalar objective.}
For fixed $\theta=(\tau,\xi)>0$ and $0\le\beta\le\gamma$,
Gaussian symmetry and the empirical-law and second-moment assumptions give
\begin{equation}
\label{eq:app_empirical_envelope_limit}
\frac1n\sum_{i=1}^n\min_{x\in\R}\left\{
\frac\beta{2\tau}(x-x_{0,i}+\tau h_i)^2
+\frac{\rho\gamma\sqrt{\delta_n}}{2\xi}x^2+\lambda|x|
\right\}
\xrightarrow{p}\mathcal M_\rho(\tau,\xi,\beta,\gamma).
\end{equation}
Together with $\delta_n\to\delta$ and
$\norm h_2^2/n\xrightarrow{p}1$, this gives pointwise convergence
$D_{\rho,n}\xrightarrow{p}D_\rho$, where $D_\rho$ is defined in
\eqref{eq:opnorm_scalar_D}.

\smallskip
\noindent\textbf{Uniform convergence on compact sets.}
Write $t=(\theta,\beta,\gamma)$ and fix a compact feasible
parameter set ${\mathcal T_4}$ with $\tau,\xi>0$. We will now show that
\begin{equation}
\label{eq:app_uniform_scalar}
\sup_{t\in{\mathcal T_4}}|D_{\rho,n}(t)-D_\rho(t)|\xrightarrow{p}0.
\end{equation}

\smallskip
\noindent\textbf{Moreau-envelope terms.}
For a coordinate in \eqref{eq:app_empirical_envelope_limit},
write $a=x_{0,i}$ and $z=-h_i$. Expanding the square gives
\begin{equation}
\label{eq:app_coordinate_parameter_expansion}
{\ell_n^{a,z}(x;t)}:=
\frac{\beta}{2\tau}(x-a)^2-\beta z(x-a)
+\frac{\beta\tau}{2}z^2
+\frac{\rho\gamma\sqrt{\delta_n}}{2\xi}x^2+\lambda|x|.
\end{equation}
Here $\tau,\xi,\beta,\gamma$ are the four components of $t$.
In the following bounds, $C_{{\mathcal T_4}}$ denotes a finite
deterministic constant depending only on ${\mathcal T_4}$ and the fixed
model parameters, independent of $n,x,a,z$. Its value may increase
from one bound to the next.

Differentiating \eqref{eq:app_coordinate_parameter_expansion}
with respect to $t$, with $x,a,z$ fixed, gives
$\|{\nabla_t\ell_n^{a,z}}\|_2\le C_{{\mathcal T_4}}(x^2+a^2+z^2)$
on ${\mathcal T_4}$, uniformly for sufficiently large $n$.
The same parameter bounds hold along every line segment joining
$t,t'\in{\mathcal T_4}$. Applying the mean value theorem along this
segment gives
\begin{equation}
\label{eq:app_coordinate_objective_bound}
|{\ell_n^{a,z}(x;t)}-{\ell_n^{a,z}(x;t')}|
\le C_{{\mathcal T_4}}(x^2+a^2+z^2)\|t-t'\|_2.
\end{equation}

{Let $x_t^*$ minimize $\ell_n^{a,z}(x;t)$ over $x\in\R$; it lies between $0$ and $a+\tau z$.}
Since $\tau$ is bounded on ${\mathcal T_4}$, applying
\eqref{eq:app_coordinate_objective_bound} at $x_{t'}^*$ gives
\begin{equation}
\label{eq:app_coordinate_minimum_comparison}
{\min_{v\in\R}\ell_n^{a,z}(v;t)}-{\min_{v\in\R}\ell_n^{a,z}(v;t')}
\le {\ell_n^{a,z}(x_{t'}^*;t)}-{\ell_n^{a,z}(x_{t'}^*;t')}
\le C_{{\mathcal T_4}}(a^2+z^2)\|t-t'\|_2.
\end{equation}
Interchanging $t,t'$ gives the same bound for the absolute
difference. Averaging over coordinates gives
$C_{{\mathcal T_4}}(\norm{x_0}_2^2+\norm h_2^2)\|t-t'\|_2/n$.

\smallskip
\noindent\textbf{Remaining terms.}
The terms outside the sum in \eqref{eq:app_finite_envelope} are
\begin{equation}
\label{eq:app_explicit_scalar_terms}
R_n(t):=
\frac{\delta_n\beta\sigma_w^2}{2\tau}
+\frac{\delta_n\beta\tau}{2}
-\frac{\delta_n\gamma^2}{2}
+\frac{\rho\gamma\sqrt{\delta_n}}{2}\xi
-\frac{\beta\tau}{2n}\norm h_2^2.
\end{equation}
Applying the mean value theorem to $R_n$ similarly gives
\begin{equation}
\label{eq:app_explicit_terms_parameter_bound}
|R_n(t)-R_n(t')|
\le C_{{\mathcal T_4}}\left(1+\frac{\norm h_2^2}{n}\right)
\|t-t'\|_2.
\end{equation}

\smallskip
\noindent\textbf{Combining the bounds.}
Since $D_{\rho,n}(t)=R_n(t)+n^{-1}\sum_{i=1}^n
{\min_{v\in\R}\ell_n^{x_{0,i},-h_i}(v;t)}$, adding the two bounds and enlarging
$C_{{\mathcal T_4}}$ yields
\begin{equation}
\label{eq:app_scalar_parameter_bound}
|D_{\rho,n}(t)-D_{\rho,n}(t')|
\le C_{{\mathcal T_4}}\left(1+
\frac{\norm{x_0}_2^2+\norm h_2^2}{n}\right)\|t-t'\|_2.
\end{equation}
The factor multiplying $\|t-t'\|_2$ is $O_p(1)$ by the
second-moment assumptions.
Apply \eqref{eq:app_coordinate_minimum_comparison} in both
directions, with $\delta_n$ replaced by $\delta$ and
$(a,z)=(X_0,Z)$. Taking expectations then shows that
$\mathcal M_\rho$ is Lipschitz on ${\mathcal T_4}$, since
$\E[X_0^2]+\E[Z^2]<\infty$. The remaining terms in
\eqref{eq:opnorm_scalar_D} are continuous, so $D_\rho$ is
continuous. Pointwise convergence
and \cite[Lemma~2.9]{newey1994large} therefore establish
\eqref{eq:app_uniform_scalar}.

\smallskip
\noindent\textbf{Removing the bounds on $\beta$ and $\gamma$.}
Define
\begin{equation}
\label{eq:app_maximized_scalar_objectives}
{\overline D_{\rho,n}^{B}}(\theta):=\max_{(\beta,\gamma)\in\mathcal C_B}
D_{\rho,n}(\theta,\beta,\gamma),\qquad
{\overline D_\rho}(\theta):=\max_{0\le\beta\le\gamma}
D_\rho(\theta,\beta,\gamma).
\end{equation}
Fix a compact set ${\mathcal T_2}\subset(0,\infty)^2$ for $\theta$.
Choosing $x=0$ in \eqref{eq:opnorm_scalar_envelope} gives
$\mathcal M_\rho\le \frac{\beta}{2\tau}\E[(X_0+\tau Z)^2]$.
Substituting into \eqref{eq:opnorm_scalar_D} and using $\beta\le\gamma$
yields $D_\rho\le C_{{\mathcal T_2}}\gamma-\delta\gamma^2/2$,
uniformly on ${\mathcal T_2}$, for a finite constant $C_{{\mathcal T_2}}$.
This is negative for $\gamma>2C_{{\mathcal T_2}}/\delta$, whereas
$(\beta,\gamma)=(0,0)$ gives zero. Thus, for
$B>2C_{{\mathcal T_2}}/\delta$, the maximum defining ${\overline D_\rho}$ can be restricted to
$\mathcal C_B$, and \eqref{eq:app_uniform_scalar} gives
\begin{equation}
\label{eq:app_uniform_maximized_scalar}
\sup_{\theta\in{\mathcal T_2}}|{\overline D_{\rho,n}^{B}}(\theta)-{\overline D_\rho}(\theta)|
\le
\sup_{\substack{\theta\in{\mathcal T_2}\\(\beta,\gamma)\in\mathcal C_B}}
|D_{\rho,n}(\theta,\beta,\gamma)-D_\rho(\theta,\beta,\gamma)|
\xrightarrow{p}0.
\end{equation}
Joint convexity of $\mathcal L_n$ in $(x,\theta)$ implies convexity
of $D_{\rho,n}$, and hence of ${\overline D_{\rho,n}^{B}}$, in $\theta$.
Equation~\eqref{eq:app_uniform_maximized_scalar} then implies that
${\overline D_\rho}$ is also convex.

\subsection{CGMT cost transfer}
\label{subsec:opnorm_cost_transfer}
Recall that $\mathsf{SPO}_\rho$ in \eqref{eq:opnorm_scalar_saddle}
is the optimal value of the scalarized AO.
Following \cite[Appendix~A, Lemma~9(b)]{thrampoulidis2018mestimators},
we compare the finite dimensional AO value $\phi_n$ in \eqref{eq:app_ao_direction}
with the value of the same AO when the error is constrained to stay
away from its prediction.
Equations~\eqref{eq:app_scalarized_ao} and
\eqref{eq:app_uniform_maximized_scalar} give
\begin{equation}
\label{eq:app_ao_value_upper_bound}
\phi_n
\le\min_{\theta>0}{\overline D_\rho}(\theta)+o_p(1)
=\mathsf{SPO}_\rho+o_p(1).
\end{equation}

\smallskip
\noindent\textbf{Larger cost away from prediction.}
For $\varepsilon>0$, define
\begin{equation}
\label{eq:app_restricted_error_set}
\mathcal X_{K,\varepsilon}
:=\{x\in\mathcal X_K:|\tau_x-\tau_\rho^*|\ge\varepsilon\},
\end{equation}
Let ${\phi_n^{\mathcal X_{K,\varepsilon}}}$ denote the AO in
\eqref{eq:app_ao_direction} with its minimization restricted to
$\mathcal X_{K,\varepsilon}$. The uniform approximation in
\eqref{eq:app_ao_uniform_replacement} also applies on this subset.
By Definition~\ref{def:opnorm_spo}, every minimizer of ${\overline D_\rho}$ has
$\tau=\tau_\rho^*$; hence continuity on any fixed compact
${\mathcal T_2}\subset(0,\infty)^2$ gives
\begin{equation}
\label{eq:app_scalar_cost_gap}
{\overline D_\rho}(\theta)\ge\mathsf{SPO}_\rho+c_\varepsilon,
\qquad \theta\in{\mathcal T_2},\quad
|\tau-\tau_\rho^*|\ge\varepsilon/2,
\end{equation}
for some $c_\varepsilon>0$, whenever the indicated set is nonempty.

\smallskip
\noindent\textbf{Bounding the restricted AO.}
Choose a minimizer $\theta^*=(\tau_\rho^*,\xi^*)>0$ of ${\overline D_\rho}$.
For each $x\in\mathcal X_K$, define its two norm parameters and
their midpoint with $\theta^*$ by
\[
\theta_x=(\tau_x,\xi_x)
=\left(\sqrt{\sigma_w^2+\frac{\norm{x-x_0}_2^2}{m}},
\frac{\norm x_2}{\sqrt n}\right),
\qquad
{\theta_x^{\mathrm{mid}}}
={(\tau_x^{\mathrm{mid}},\xi_x^{\mathrm{mid}})}
=\frac{\theta_x+\theta^*}{2}.
\]
The midpoint stays away from zero even when $\theta_x$ is on the
boundary since ${\tau_x^{\mathrm{mid}}}\ge\tau_\rho^*/2>0$ and ${\xi_x^{\mathrm{mid}}}\ge\xi^*/2>0$.
Since $\theta_x$ is bounded on $\mathcal X_K$, the midpoints and
$\theta^*$ lie in a fixed compact ${\mathcal T_2}\subset(0,\infty)^2$
with high probability, so \eqref{eq:app_uniform_maximized_scalar} applies.
Choose $B$ large enough for \eqref{eq:app_dual_domain_bound} and
\eqref{eq:app_uniform_maximized_scalar} on ${\mathcal T_2}$.

For $\theta_x>0$, the quadratic representations
\eqref{eq:app_tau_quadratic_representation}--\eqref{eq:app_xi_quadratic_representation}
are exact at $\theta_x$. Since \eqref{eq:app_finite_scalar} minimizes
over all vectors, ${\overline D_{\rho,n}^{B}}(\theta_x)$ is a lower bound for the cost
at $x$ in \eqref{eq:app_ao_uniform_replacement}.
Convexity at the midpoint gives
\[
\begin{aligned}
{\overline D_{\rho,n}^{B}}({\theta_x^{\mathrm{mid}}})
&\le \tfrac12 {\overline D_{\rho,n}^{B}}(\theta_x)+\tfrac12 {\overline D_{\rho,n}^{B}}(\theta^*),\\
{\overline D_{\rho,n}^{B}}(\theta_x)-{\overline D_{\rho,n}^{B}}(\theta^*)
&\ge 2\bigl({\overline D_{\rho,n}^{B}}({\theta_x^{\mathrm{mid}}})-{\overline D_{\rho,n}^{B}}(\theta^*)\bigr).
\end{aligned}
\]
Thus a positive cost gap at the midpoint forces at least twice
that gap at the original point, as in the convexity argument of
\cite[Appendix~B.7, proof of Lemma~9(b)]{thrampoulidis2018mestimators}.
The bound extends to zero coordinates by taking limits from positive
values in \eqref{eq:app_tau_quadratic_representation}--\eqref{eq:app_xi_quadratic_representation}
and using continuity of ${\overline D_{\rho,n}^{B}}$ at the positive midpoint.
Minimizing over $\mathcal X_{K,\varepsilon}$ and using
\eqref{eq:app_ao_uniform_replacement} gives
\begin{equation}
\label{eq:app_midpoint_bound}
{\phi_n^{\mathcal X_{K,\varepsilon}}}
\ge\min_{x\in\mathcal X_{K,\varepsilon}}
\left\{2{\overline D_{\rho,n}^{B}}({\theta_x^{\mathrm{mid}}})-{\overline D_{\rho,n}^{B}}(\theta^*)\right\}+o_p(1).
\end{equation}
For $x\in\mathcal X_{K,\varepsilon}$,
$|{\tau_x^{\mathrm{mid}}}-\tau_\rho^*|=|\tau_x-\tau_\rho^*|/2\ge\varepsilon/2$.
Since ${\overline D_\rho}(\theta^*)=\mathsf{SPO}_\rho$,
\eqref{eq:app_uniform_maximized_scalar} and
\eqref{eq:app_scalar_cost_gap} give, uniformly on this set,
\[
{\overline D_{\rho,n}^{B}}({\theta_x^{\mathrm{mid}}})\ge\mathsf{SPO}_\rho+c_\varepsilon+o_p(1),
\qquad
{\overline D_{\rho,n}^{B}}(\theta^*)=\mathsf{SPO}_\rho+o_p(1).
\]
Substituting into \eqref{eq:app_midpoint_bound} gives
\begin{equation}
\label{eq:app_restricted_cost_bound}
{\phi_n^{\mathcal X_{K,\varepsilon}}}
\ge\mathsf{SPO}_\rho+2c_\varepsilon+o_p(1).
\end{equation}

\smallskip
\noindent\textbf{Transfer to the original problem.}
The bounds \eqref{eq:app_ao_value_upper_bound} and
\eqref{eq:app_restricted_cost_bound} satisfy the conditions of
\cite[Theorem~3(iii)]{thrampoulidis2018mestimators}, with costs
$\mathsf{SPO}_\rho$ and $\mathsf{SPO}_\rho+2c_\varepsilon$. Hence the bounded PO optimizer lies
outside $\mathcal X_{K,\varepsilon}$ with high probability.
The bounds in Appendix~\ref{subsec:opnorm_bounded_domains} identify
it with an optimizer of the original problem. Since $\varepsilon>0$
is arbitrary,
\begin{equation}
\label{eq:app_po_tau_convergence}
\tau_{\hat x_\rho}\xrightarrow{p}\tau_\rho^*.
\end{equation}
Finally, \eqref{eq:app_tau_quadratic_representation} gives
\begin{equation}
\label{eq:app_po_mse_convergence}
\frac{\norm{\hat x_\rho-x_0}_2^2}{n}
=\delta_n\bigl(\tau_{\hat x_\rho}^2-\sigma_w^2\bigr)
\xrightarrow{p}\delta\bigl((\tau_\rho^*)^2-\sigma_w^2\bigr)
=\mathcal E_\rho^2,
\end{equation}
which proves \eqref{eq:opnorm_error_magnitude}. \hfill$\square$

\begingroup
\setlength{\abovedisplayskip}{4pt plus 1pt minus 1pt}
\setlength{\belowdisplayskip}{4pt plus 1pt minus 1pt}
\setlength{\abovedisplayshortskip}{0pt plus 1pt}
\setlength{\belowdisplayshortskip}{4pt plus 1pt minus 1pt}
\section{Zero-Solution Regime}
\label{app:opnorm_zero_solution}

\par\begingroup
Let $F$ denote the objective in \eqref{eq:opnorm_robust_lasso_equiv},
and let $B_2$ and $B_\infty$ denote the Euclidean and $\ell_\infty$
unit balls. For $y\neq0$, the subgradient at zero is
\begin{equation}
\label{eq:app_zero_objective_subgradient}
  \partial F(0)
  =
  -A^\top y+\rho\norm{y}_2B_2+\lambda B_\infty .
\end{equation}
Since $F$ is convex, $x=0$ is optimal if and only if
$0\in\partial F(0)$, or equivalently,
\begin{equation}
\label{eq:app_zero_min_s}
  \min_{\norm{s}_\infty\le1}
  \norm{A^\top y-\lambda s}_2
  \le
  \rho\norm{y}_2 .
\end{equation}
The minimizing vector $\lambda s$ clips each coordinate of $A^\top y$
to $[-\lambda,\lambda]$. The difference is $S_\lambda(A^\top y)$, so
\begin{equation}
\label{eq:app_zero_threshold_norm}
  \min_{\norm{s}_\infty\le1}
  \norm{A^\top y-\lambda s}_2
  =
  \norm{S_\lambda(A^\top y)}_2 .
\end{equation}
Therefore,
\begin{equation}
\label{eq:app_zero_solution_condition}
  x=0 \text{ is optimal}
  \quad\Longleftrightarrow\quad
  \norm{S_\lambda(A^\top y)}_2\le \rho\norm{y}_2 .
\end{equation}
Assumption~\ref{asm:opnorm_nonzero} imposes the strict reverse
inequality and therefore excludes $x=0$ as a minimizer.
\par\endgroup
\endgroup

\par\begingroup
\setlength{\abovedisplayskip}{6pt plus 1pt minus 1pt}
\setlength{\belowdisplayskip}{6pt plus 1pt minus 1pt}
\setlength{\abovedisplayshortskip}{2pt plus 1pt}
\setlength{\belowdisplayshortskip}{5pt plus 1pt minus 1pt}
\section{An AMP-Type Iteration Allowing Zero Residuals}
\label{app:opnorm_zero_residual_extension}
\raggedbottom

Following \cite[Appendix~A]{malik2026cgmtamp},
Appendix~\ref{subsec:opnorm_general_fixed_points} compares the PO and AO optimality conditions
to obtain the finite dimensional fixed-point equations.
Appendix~\ref{subsec:opnorm_general_scalar_equations} then derives the scalar AO
equations, and Appendix~\ref{subsec:opnorm_general_coefficient_limits}
proves the convergence in \eqref{eq:app_general_coefficient_limits}
and identifies the Onsager term.
Appendix~\ref{subsec:opnorm_continuous_iteration} then derives the updates
in Algorithms~\ref{alg:opnorm_cgmt_amp} and~\ref{alg:opnorm_continuous_cgmt}. Throughout, we assume $\rho,\lambda>0$.

\begingroup
\subsection{Fixed points from the PO and AO}
\label{subsec:opnorm_general_fixed_points}

With $e=x-x_0$ and $G=\sqrt m A$, recall
\eqref{eq:opnorm_po}--\eqref{eq:opnorm_ao}:
\begin{equation}
\label{eq:app_general_po_ao}
\begin{aligned}
 \text{PO:}\quad \Phi_\rho(G)
 &=\min_e\max_{(\alpha,u):\,\norm u_2\le\alpha}
 \left\{\frac{u^\top Ge}{\sqrt m}-u^\top w
       +\rho\alpha\norm{x_0+e}_2-\frac{\alpha^2}{2}
       +\lambda\norm{x_0+e}_1\right\},\\
 \text{AO:}\quad \phi_\rho(g,h)
 &=\min_e\max_{(\alpha,u):\,\norm u_2\le\alpha}
 \left\{\frac{\norm e_2g^\top u+\norm u_2h^\top e}{\sqrt m}
       -u^\top w+\rho\alpha\norm{x_0+e}_2-\frac{\alpha^2}{2}
       +\lambda\norm{x_0+e}_1\right\}.
\end{aligned}
\end{equation}
Here $g\in\R^m$ and $h\in\R^n$ are independent standard Gaussian
vectors, independent of $(x_0,w)$. Under
Assumptions~\ref{asm:opnorm_ao_po_matching}--\ref{asm:opnorm_kkt_selection},
the two problems share a selected solution and
$p^*\in\partial\norm{x^*}_1$. For the equations below, assume
$\norm{x^*}_2,\norm{e^*}_2,\norm{u^*}_2>0$.

\smallskip
\noindent\textbf{PO stationarity.}
Maximizing over $(\alpha,u)$ and differentiating in $e$ gives
\begin{equation}
\label{eq:app_general_po_stationarity}
\begin{aligned}
 \alpha^*&=\norm{y-Ax^*}_2+\rho\norm{x^*}_2,\qquad
 u^*=-\alpha^*s^*,\qquad s^*\in\partial\norm{y-Ax^*}_2,\\
 0&=A^\top u^*+\rho\alpha^*\frac{x^*}{\norm{x^*}_2}+\lambda p^*.
\end{aligned}
\end{equation}
Here $s^*$ is a subgradient of the Euclidean norm at $y-Ax^*$,
the difference between the observed and predicted measurements.
It has norm one when $y-Ax^*\ne0$ and norm at most one otherwise.
Thus $\norm{u^*}_2=\alpha^*$ when $y-Ax^*\ne0$, whereas
$\norm{u^*}_2\le\alpha^*$ when $y=Ax^*$.

\smallskip
\noindent\textbf{AO stationarity.}
Differentiating the AO in \eqref{eq:app_general_po_ao} in $e$ gives
\begin{equation}
\label{eq:app_general_ao_stationarity}
 \widehat c(x^*-x_0)+\frac{\norm{u^*}_2}{\sqrt m}h
       +\rho\alpha^*\frac{x^*}{\norm{x^*}_2}+\lambda p^*=0,
 \qquad \widehat c:=\frac{g^\top u^*}{\sqrt m\norm{e^*}_2}.
\end{equation}
Assume $\widehat c>0$, and set
$\widehat\tau:=\norm{u^*}_2/(\sqrt m\,\widehat c)$ and
$\widehat\theta:=\lambda/\widehat c$.
Appendix~\ref{subsec:opnorm_general_coefficient_limits} gives conditions
under which these positivity requirements hold with high probability.
Dividing \eqref{eq:app_general_ao_stationarity} by $\widehat c$
gives the optimality condition for
\begin{equation}
\label{eq:app_general_ao_proximal}
 v^*:=x_0-\widehat\tau h,\qquad
 x^*=\argmin_{x\in\R^n}\left\{
 \frac12\norm{x-v^*}_2^2
 +\frac{\rho\alpha^*}{\widehat c}\norm x_2
 +\widehat\theta\norm x_1\right\}.
\end{equation}
Its minimizer is a soft threshold followed by scaling:
\begin{equation}
\label{eq:app_general_finite_shrinkage}
 x^*=\Gamma_*S_{\widehat\theta}(v^*),\qquad
 \Gamma_*=\left(1+\frac{\rho\alpha^*}
                            {\widehat c\norm{x^*}_2}\right)^{-1}.
\end{equation}

\smallskip
\noindent\textbf{Comparing PO and AO.}
Subtracting the first equation in \eqref{eq:app_general_ao_stationarity}
from the last equation in \eqref{eq:app_general_po_stationarity}
and dividing by $\widehat c$ gives
\begin{equation}
\label{eq:app_general_finite_channel}
 v^*=x^*+A^\top\underbrace{\left(-\frac{u^*}{\widehat c}\right)}_{=:z^*}
 =x_0-\widehat\tau h,\qquad
 \frac{\norm{z^*}_2}{\sqrt m}=\widehat\tau.
\end{equation}
When $y\ne Ax^*$, $z^*=(\alpha^*/\widehat c)s^*$ has the same
direction as $y-Ax^*$. Hence
\begin{equation}
\label{eq:app_general_finite_complementarity}
 z^*=y-Ax^*+bz^*,\qquad
 b:=1-\frac{\norm{y-Ax^*}_2}{\norm{z^*}_2}.
\end{equation}
When $y=Ax^*$, the same equation holds with $b=1$.
These are the three fixed-point equations, with
$\lambda=\widehat c\,\widehat\theta$.
\par\endgroup

\begingroup
\subsection{Equations from the scalar AO}
\label{subsec:opnorm_general_scalar_equations}

We now use the scalar AO to determine the limits of
$\widehat c,\widehat\tau,\widehat\theta,\Gamma_*$, and $b$
in the fixed-point equations.
We first find the minimizer over $x$ and then derive the equations
satisfied by the saddle values. Combining these equations gives
the Onsager term.
The derivation in Appendix~\ref{app:opnorm_scalar_derivation} gives
\begin{equation}
\label{eq:app_general_scalar_ao}
 \phi_n\xrightarrow{p}\mathsf{SPO}_\rho
 =\min_{\tau,\xi>0}\max_{0\le\beta\le\gamma}
 D_\rho(\tau,\xi,\beta,\gamma),
\end{equation}
where \eqref{eq:opnorm_scalar_D}--\eqref{eq:opnorm_scalar_envelope} give
\begin{equation}
\label{eq:app_general_scalar_objective}
 D_\rho(\tau,\xi,\beta,\gamma)
 =\frac{\delta\beta\sigma_w^2}{2\tau}
   +\frac{\delta\beta\tau}{2}-\frac{\delta\gamma^2}{2}
   +\frac{\rho\gamma\sqrt\delta\,\xi}{2}-\frac{\beta\tau}{2}
   +\E\left[
 \min_{x\in\R}\left\{
 \frac{\beta}{2\tau}(x-X_0-\tau Z)^2
 +\frac{\rho\gamma\sqrt\delta}{2\xi}x^2+\lambda|x|
 \right\}\right].
\end{equation}
Here $\beta$ and $\gamma$ correspond to $\norm u_2/\sqrt m$ and
$\alpha/\sqrt m$, and $Z\sim\mathcal N(0,1)$ is independent of $X_0$.
Let $(\tau_*,\xi_*,\beta_*,\gamma_*)$ be a saddle of
\eqref{eq:app_general_scalar_ao}, with $\tau_*,\xi_*,\beta_*>0$.
At these values, the minimizer over $x$ in
\eqref{eq:app_general_scalar_objective} is $T_*(X_0+\tau_*Z)$, where
\begin{equation}
\label{eq:app_general_scalar_shrinkage}
 T_*(v)=\bar\Gamma_*S_{\theta_*}(v),\qquad
 c_*:=\frac{\beta_*}{\tau_*},\qquad
 \theta_*=\frac{\lambda}{c_*},\qquad
 \bar\Gamma_*=\left(1+\frac{\rho\gamma_*\sqrt\delta}{c_*\xi_*}\right)^{-1}.
\end{equation}
This has the same soft-threshold form as
\eqref{eq:app_general_finite_shrinkage}.
Under its stated assumptions,
Appendix~\ref{subsec:opnorm_general_coefficient_limits} shows that
$\widehat c,\widehat\tau,\widehat\theta,\Gamma_*$ converge to
$c_*,\tau_*,\theta_*,\bar\Gamma_*$, respectively.
Below, we derive the KKT conditions for $\tau,\xi,\beta,\gamma$.
Together, they give the equations in
\eqref{eq:app_general_scalar_kkt_system} and the expression for
$\bar b_*$ in \eqref{eq:app_general_scalar_complementarity}.

\smallskip
\noindent\textbf{KKT condition for $\tau$.}
Stationarity of $D_\rho$ in \eqref{eq:app_general_scalar_objective}
with respect to $\tau$, using $\E[Z^2]=1$, gives
\begin{equation}
\label{eq:app_general_tau_stationarity}
 0=\partial_\tau D_\rho
 =\frac{\beta_*}{2}
 \left[\delta-\frac{\delta\sigma_w^2+
 \E[(T_*(X_0+\tau_*Z)-X_0)^2]}{\tau_*^2}\right].
\end{equation}

\smallskip
\noindent\textbf{KKT condition for $\xi$.}
Stationarity of $D_\rho$ with respect to $\xi$ gives
\begin{equation}
\label{eq:app_general_xi_stationarity}
 0=\partial_\xi D_\rho
 =\frac{\rho\gamma_*\sqrt\delta}{2}
 \left[1-\frac{\E[T_*(X_0+\tau_*Z)^2]}{\xi_*^2}\right].
\end{equation}

\smallskip
\noindent\textbf{KKT condition for $\gamma$.}
Differentiating $D_\rho$ with respect to $\gamma$ and using
\eqref{eq:app_general_xi_stationarity} gives
\begin{equation}
\label{eq:app_general_gamma_derivative}
 \partial_\gamma D_\rho=-\delta\gamma_*+\rho\sqrt\delta\,\xi_*.
\end{equation}
Maximization over $\gamma\ge\beta_*$ gives $\partial_\gamma D_\rho\le0$,
with equality when $\gamma_*>\beta_*$.
At $\gamma_*=\beta_*$, only increases in $\gamma$ are feasible,
so a positive derivative would contradict optimality.

\smallskip
\noindent\textbf{KKT condition for $\beta$.}
Differentiating $D_\rho$ with respect to $\beta$ and using
\eqref{eq:app_general_tau_stationarity} together with $\E[ZX_0]=0$ gives
\begin{equation}
\label{eq:app_general_beta_derivative}
 \partial_\beta D_\rho
 =\delta\tau_*-\E[ZT_*(X_0+\tau_*Z)].
\end{equation}
Increasing or decreasing $\beta$ and $\gamma$ by the same sufficiently
small amount preserves $0\le\beta\le\gamma$, since $\beta_*>0$.
Optimality therefore gives $(\partial_\beta+\partial_\gamma)D_\rho=0$.
Gaussian integration by parts then gives
\begin{equation}
\label{eq:app_general_scalar_onsager}
 0=(\partial_\beta+\partial_\gamma)D_\rho
 =\delta\tau_*-\delta\gamma_*+\rho\sqrt\delta\,\xi_*
      -\tau_*\E[T_*'(X_0+\tau_*Z)].
\end{equation}
Since $T_*'(v)=\bar\Gamma_*\mathbf1\{|v|>\theta_*\}$ away from the
thresholds, the four KKT conditions become
\begin{equation}
\label{eq:app_general_scalar_kkt_system}
\begin{aligned}
 \tau_*^2
 &=\sigma_w^2+\frac1\delta
       \E[(T_*(X_0+\tau_*Z)-X_0)^2],\\
 \xi_*^2&=\E[T_*(X_0+\tau_*Z)^2],\\
 \gamma_*&=\max\left\{\beta_*,\frac{\rho\xi_*}{\sqrt\delta}\right\},\\
 \tau_*\left[1-\frac{\bar\Gamma_*}{\delta}
       \mathbb P\{|X_0+\tau_*Z|>\theta_*\}\right]
 &=\gamma_*-\frac{\rho\xi_*}{\sqrt\delta}.
\end{aligned}
\end{equation}
The last equation identifies the limiting Onsager coefficient:
\begin{equation}
\label{eq:app_general_scalar_complementarity}
 \underbrace{1-\frac{\gamma_*-\rho\xi_*/\sqrt\delta}{\tau_*}}_{=:\bar b_*}
 =\frac1\delta\E[T_*'(X_0+\tau_*Z)]
 =\frac{\bar\Gamma_*}{\delta}
    \mathbb P\{|X_0+\tau_*Z|>\theta_*\}\le1.
\end{equation}
Equations~\eqref{eq:app_general_scalar_kkt_system}--\eqref{eq:app_general_scalar_complementarity}
give two cases. If $\beta_*>\rho\xi_*/\sqrt\delta$, then
$\gamma_*=\beta_*$ and $\bar b_*<1$.
If $\beta_*\le\rho\xi_*/\sqrt\delta$, then
$\gamma_*=\rho\xi_*/\sqrt\delta$ and $\bar b_*=1$.
In this case, \eqref{eq:app_general_scalar_shrinkage} simplifies to
$\bar\Gamma_*=c_*/(c_*+\rho^2)$.
\par\endgroup

\begingroup
\subsection{Convergence of the scalars}
\label{subsec:opnorm_general_coefficient_limits}

We now connect the finite fixed points to
\eqref{eq:app_general_scalar_kkt_system}. Define
\begin{equation}
\label{eq:app_general_finite_scales}
 \widehat\beta:=\frac{\norm{u^*}_2}{\sqrt m},\qquad
 \widehat\gamma:=\frac{\alpha^*}{\sqrt m},\qquad
 \widehat\xi:=\frac{\norm{x^*}_2}{\sqrt n},\qquad \delta_n:=\frac mn.
\end{equation}
In addition to the hypotheses of Theorem~\ref{thm:opnorm_error_magnitude}
and Assumptions~\ref{asm:opnorm_nonzero}--\ref{asm:opnorm_kkt_selection},
assume $x^*\ne0$ with high probability and that
\eqref{eq:app_general_scalar_ao} has a saddle
$(\tau_*,\xi_*,\beta_*,\gamma_*)$, with
$\tau_*,\xi_*,\beta_*>0$ and $\tau_*^2>\sigma_w^2$.
The entries of $x_0$ and $w$ are i.i.d. within each vector,
the vectors are independent, and the matched $g,h$ retain their
independent Gaussian laws and independence from $(x_0,w)$.
We also assume
\begin{equation}
\label{eq:app_general_required_limits}
 \widehat\beta\xrightarrow{p}\beta_*.
\end{equation}
Under these assumptions, we prove
\begin{equation}
\label{eq:app_general_coefficient_limits}
 \widehat\gamma\xrightarrow{p}\gamma_*,\quad
 \widehat\tau\xrightarrow{p}\tau_*,\quad
 \widehat\xi\xrightarrow{p}\xi_*,\quad
 \widehat c\xrightarrow{p}c_*,\quad
 \widehat\theta\xrightarrow{p}\theta_*,\quad
 \Gamma_*\xrightarrow{p}\bar\Gamma_*,\quad
 b\xrightarrow{p}\bar b_*.
\end{equation}

\par\begingroup
\smallskip
\noindent\textbf{Uniqueness of the saddle.}
The hypotheses of Theorem~\ref{thm:opnorm_error_magnitude} give a
unique $\tau_*$. We now show that $\gamma_*,\beta_*,\xi_*$ are also
unique, so no additional uniqueness assumption is needed for the
limits above.

First, fix $(\tau_*,\xi_*)$ from one saddle. The saddle inequalities
imply that $(\beta,\gamma)$ from any other saddle must also maximize
$D_\rho$ at this same $(\tau_*,\xi_*)$.
The coordinate minimum in \eqref{eq:app_general_scalar_objective}
is concave in $(\beta,\gamma)$; together with the strictly concave
term $-\delta\gamma^2/2$, this shows that $\gamma_*$ is unique.

Next, fix this $\gamma_*$. If two values of $\beta$ both maximized
$D_\rho$, equality in the concavity inequality would require their
unique coordinate minimizers to agree almost surely. For a positive
input $v$, the minimizer is
\begin{equation}
\label{eq:app_general_beta_minimizer}
 x_\beta(v)=
 \frac{(\beta v-\lambda\tau_*)_+}
      {\beta+\rho\gamma_*\sqrt\delta\,\tau_*/\xi_*}.
\end{equation}
Different values of $\beta$ give different minimizers for sufficiently
large $v$, and $X_0+\tau_*Z$ has positive probability of taking such
values. Thus $\beta_*$ is unique.

Finally, \eqref{eq:app_general_scalar_shrinkage} and the $\xi$ equation
in \eqref{eq:app_general_scalar_kkt_system} give, since $\xi_*>0$,
\begin{equation}
\label{eq:app_general_unique_xi}
 \xi_*=
 \sqrt{\E\!\left[S_{\lambda\tau_*/\beta_*}(X_0+\tau_*Z)^2\right]}
 -\frac{\rho\gamma_*\sqrt\delta\,\tau_*}{\beta_*}.
\end{equation}
The right-hand side depends only on the already unique
$\tau_*,\beta_*,\gamma_*$, so $\xi_*$ is unique as well.
\par\endgroup

\smallskip
\noindent\textbf{Convergence of $\widehat\gamma$.}
As in \cite[Appendix~A-C]{malik2026cgmtamp}, consider the following perturbed versions of the PO and scalar AO:
\begin{equation}
\label{eq:app_general_perturbed_values}
\begin{aligned}
 V_n(s)&:=\frac1n\min_x\left\{
 \frac{s}{2}(\norm{y-Ax}_2+\rho\norm x_2)^2+\lambda\norm x_1
 \right\},\\
 V(s)&:=\min_{\tau,\xi>0}\max_{0\le\beta\le\gamma}
 \left\{D_\rho(\tau,\xi,\beta,\gamma)
       +\frac{\delta\gamma^2}{2}(1-s^{-1})\right\}.
\end{aligned}
\end{equation}
We first show that the perturbed scalar problems in
\eqref{eq:app_general_perturbed_values} have saddles in a common compact
set for $s$ near $1$.
Choose a small closed ball $\mathcal T_2\subset(0,\infty)^2$
centered at $(\tau_*,\xi_*)$.
To bound $\beta$ and $\gamma$, we use the bound preceding
\eqref{eq:app_uniform_maximized_scalar}, which becomes
\[
 D_\rho+\frac{\delta\gamma^2}{2}(1-s^{-1})
 \le C\gamma-\frac{\delta\gamma^2}{2s}
\]
on this ball, with $C$ independent of $s$ near $1$.
For sufficiently large $\gamma$, the right-hand side is negative,
whereas $\beta=\gamma=0$ gives zero.
We can therefore restrict the maximization to $0\le\beta\le\gamma\le B$,
with the same $B$ for all $s$ sufficiently close to $1$.

We next show that the minimizers $(\tau,\xi)$ of the perturbed scalar
problem in \eqref{eq:app_general_perturbed_values} remain inside
$\mathcal T_2$ for $s$ near $1$.
With the maximization now bounded, the change in the maximized objective
is at most
\[
 \frac{\delta B^2}{2}|1-s^{-1}|\longrightarrow0
 \qquad\text{as }s\to1,
\]
uniformly on $\mathcal T_2$.
At $s=1$, the objective is larger at every boundary point than at
$(\tau_*,\xi_*)$, by uniqueness. Continuity and the bound above ensure
that this remains true for $s$ near $1$.
If a minimizer were outside the ball, the segment from
$(\tau_*,\xi_*)$ to it would cross the boundary. Convexity would make
the objective at that crossing no larger than at $(\tau_*,\xi_*)$,
hence a contradiction. Thus every minimizer lies inside the ball.

We have thus bounded both the minimizing and maximizing variables.
Continuity on these compact sets, together with Sion's minimax theorem
\cite[Theorem~3.4]{sion1958minimax}, ensures that the scalar problem in
\eqref{eq:app_general_perturbed_values} has a saddle point within these
bounds for every $s$ satisfying $|s-1|\le\varepsilon_0$, where
$0<\varepsilon_0<1$.
Since $s$ stays bounded away from zero and infinity, the bounds and CGMT
argument in Appendix~\ref{app:opnorm_scalar_derivation} give
$V_n(s)\xrightarrow{p}V(s)$ pointwise for $|s-1|\le\varepsilon_0$.
Using the optimizer at $s=1$ as a candidate at $1\pm\varepsilon$ gives
\begin{equation}
\label{eq:app_general_value_slope_bounds}
 \frac{V_n(1+\varepsilon)-V_n(1)}{\varepsilon}
 \le\frac{\delta_n\widehat\gamma^2}{2}
 \le\frac{V_n(1)-V_n(1-\varepsilon)}{\varepsilon},
 \qquad 0<\varepsilon\le\varepsilon_0.
\end{equation}
The envelope theorem gives $V'(1)=\delta\gamma_*^2/2$.
Taking $n\to\infty$ and then $\varepsilon\downarrow0$, both bounds in
\eqref{eq:app_general_value_slope_bounds} approach this value, proving
$\widehat\gamma\xrightarrow{p}\gamma_*$.
If the residual is nonzero with high probability and
$\beta_*=\gamma_*$, then $\widehat\beta=\widehat\gamma$ also proves
\eqref{eq:app_general_required_limits}. Otherwise,
\eqref{eq:app_general_required_limits} remains an assumption.

\smallskip
\noindent\textbf{Convergence of $\widehat\tau$, $\widehat c$, and $\widehat\theta$.}
We first determine $\widehat\tau$.
Theorem~\ref{thm:opnorm_error_magnitude} gives
$\widehat\sigma:=\norm{e^*}_2/\sqrt m
\xrightarrow{p}\sqrt{\tau_*^2-\sigma_w^2}>0$.
Maximization over the direction of $u$ in the AO
\eqref{eq:app_general_po_ao} gives
$u^*=\norm{u^*}_2(\widehat\sigma g-w)/\norm{\widehat\sigma g-w}_2$.
Substituting this into the definitions of $\widehat c$ and
$\widehat\tau$ gives
\begin{equation}
\label{eq:app_general_tau_limit}
 \widehat\tau
 =\frac{\norm{\widehat\sigma g-w}_2/\sqrt m}
        {\norm g_2^2/m-g^\top w/(m\widehat\sigma)}
 \xrightarrow{p}\tau_*.
\end{equation}
Indeed, $\norm g_2^2/m\xrightarrow{p}1$,
$g^\top w/m\xrightarrow{p}0$, and
$\norm w_2^2/m\xrightarrow{p}\sigma_w^2$ make the numerator tend
to $\tau_*$ and the denominator to one.
Having obtained the limit of $\widehat\tau$,
\eqref{eq:app_general_required_limits} determines the limit of
$\widehat c$. The definition of $\widehat\theta$ then gives
\begin{equation}
\label{eq:app_general_residual_channel}
 \widehat c=\frac{\widehat\beta}{\widehat\tau}\xrightarrow{p}c_*>0,
 \qquad\widehat\theta=\frac{\lambda}{\widehat c}\xrightarrow{p}\theta_*.
\end{equation}
These limits ensure $\norm{e^*}_2,\norm{u^*}_2,\widehat c>0$
with high probability.

\par\begingroup
The direction of $u^*$ above and $z^*=-u^*/\widehat c$ also give
\begin{equation}
\label{eq:app_general_noise_channel}
 \widehat k z^*=w-\widehat\sigma g,\qquad
 \widehat k:=\frac{\norm{\widehat\sigma g-w}_2}{\sqrt m\,\widehat\tau}
 \xrightarrow{p}1.
\end{equation}
Together with \eqref{eq:app_general_finite_channel}, this proves
Lemma~\ref{lem:opnorm_ao_channels}.
\par\endgroup

\smallskip
\noindent\textbf{Convergence of $\widehat\xi$ and $\Gamma_*$.}
We next determine the norm of $x^*$ using its soft-threshold
representation in \eqref{eq:app_general_finite_shrinkage}.
The parameters $\widehat\tau,\widehat\theta$ depend on the same data
as the coordinates being averaged. We therefore first replace them by
their deterministic limits. The following bound shows that the norm
of the change, divided by $\sqrt n$, tends to zero:
\begin{equation}
\label{eq:app_general_threshold_continuity}
 \frac{\norm{S_{\widehat\theta}(x_0-\widehat\tau h)
           -S_{\theta_*}(x_0-\tau_*h)}_2}{\sqrt n}
 \le |\widehat\tau-\tau_*|\frac{\norm h_2}{\sqrt n}
       +|\widehat\theta-\theta_*|\xrightarrow{p}0.
\end{equation}
With the parameters now fixed at $\tau_*,\theta_*$, the law of large
numbers applies to the squared soft-thresholded coordinates.
Taking norms in \eqref{eq:app_general_finite_shrinkage} therefore gives
\begin{equation}
\label{eq:app_general_signal_norm_limit}
 \widehat\xi
 =\frac{\norm{S_{\widehat\theta}(x_0-\widehat\tau h)}_2}{\sqrt n}
     -\frac{\rho\sqrt{\delta_n}\widehat\gamma}{\widehat c}
 \xrightarrow{p}
 \sqrt{\E[S_{\theta_*}(X_0+\tau_*Z)^2]}
     -\frac{\rho\sqrt\delta\,\gamma_*}{c_*}
 =\xi_*.
\end{equation}
The last equality follows from
\eqref{eq:app_general_scalar_shrinkage} and the $\xi_*$ equation in
\eqref{eq:app_general_scalar_kkt_system}. Substituting these limits
into \eqref{eq:app_general_finite_shrinkage} gives
\[
 \Gamma_*=\left(1+\frac{\rho\sqrt{\delta_n}\widehat\gamma}
                              {\widehat c\,\widehat\xi}\right)^{-1}
 \xrightarrow{p}\bar\Gamma_*.
\]

\smallskip
\noindent\textbf{Convergence of $b$.}
We have now established the limits needed to determine $b$.
Equations~\eqref{eq:app_general_po_stationarity} and
\eqref{eq:app_general_finite_complementarity} express it in terms of
$\widehat\gamma,\widehat\xi,\widehat\tau$, so substituting their limits gives
\begin{equation}
\label{eq:app_general_residual_limit}
\begin{aligned}
 \frac{\norm{y-Ax^*}_2}{\sqrt m}
 &=\widehat\gamma-\frac{\rho\widehat\xi}{\sqrt{\delta_n}}
 \xrightarrow{p}\gamma_*-\frac{\rho\xi_*}{\sqrt\delta},\\
 b&=1-\frac{\widehat\gamma-\rho\widehat\xi/\sqrt{\delta_n}}
                 {\widehat\tau}
 \xrightarrow{p}\bar b_*.
\end{aligned}
\end{equation}
Finally, $v^*=x_0-\widehat\tau h$ by
\eqref{eq:app_general_finite_channel}.
Since $\tau_*>0$, $X_0+\tau_*Z$ has no mass at the thresholds
$\pm\theta_*$.
Applying \cite[Lemma~4]{malik2026cgmtamp} to
$\mathbf1\{|v_i^*|>\widehat\theta\}$ and using
\eqref{eq:app_general_scalar_complementarity} therefore gives
\begin{equation}
\label{eq:app_general_empirical_onsager}
 \frac{\Gamma_*}{m}\#\{i:|v_i^*|>\widehat\theta\}
 \xrightarrow{p}\frac{\bar\Gamma_*}{\delta}
 \mathbb P\{|X_0+\tau_*Z|>\theta_*\}=\bar b_*,
 \qquad
 b-\frac{\Gamma_*}{m}\#\{i:|v_i^*|>\widehat\theta\}
 \xrightarrow{p}0.
\end{equation}

\par\endgroup

\subsection{From fixed points to algorithms}
\label{subsec:opnorm_continuous_iteration}

We now use the fixed-point equations to construct the iterations.
Recall that the PO--AO comparison in
Appendix~\ref{subsec:opnorm_general_fixed_points} gave
\eqref{eq:app_general_finite_shrinkage}--\eqref{eq:app_general_finite_complementarity}:
\begin{equation}
\label{eq:app_iteration_fixed_points_recall}
\begin{aligned}
 v^*&=x^*+A^\top z^*,\qquad
 x^*=\Gamma_*S_{\widehat\theta}(v^*),\qquad
 z^*=y-Ax^*+bz^*,\\
 \widehat\theta&=\frac{\lambda}{\widehat c},\qquad
 \Gamma_*=\left(1+\frac{\rho\alpha^*}{\widehat c\norm{x^*}_2}\right)^{-1},
 \qquad b=1-\frac{\norm{y-Ax^*}_2}{\norm{z^*}_2},
\end{aligned}
\end{equation}
where $\alpha^*=\norm{y-Ax^*}_2+\rho\norm{x^*}_2$.
Appendix~\ref{subsec:opnorm_general_coefficient_limits} establishes
$\widehat c\xrightarrow{p}c_*:=\beta_*/\tau_*$ and the empirical
approximation of $b$ in \eqref{eq:app_general_empirical_onsager},
under its stated assumptions.
We first recover Algorithm~\ref{alg:opnorm_cgmt_amp} when $y\ne Ax^*$ and then rewrite the same fixed-point equations to obtain an iteration
that also allows $y=Ax^*$.

\smallskip
\noindent\textbf{Nonzero residual case.}
If $y\ne Ax^*$, the PO conditions in
\eqref{eq:app_general_po_stationarity} give
$\alpha^*=\norm{u^*}_2=\widehat c\norm{z^*}_2$.
Substituting this into the formula for $\Gamma_*$ and using
$\norm{x^*}_2=\Gamma_*\norm{S_{\widehat\theta}(v^*)}_2$ gives
\begin{equation}
\label{eq:app_general_nonzero_residual}
 \Gamma_*=1-\frac{\rho\norm{z^*}_2}
                       {\norm{S_{\widehat\theta}(v^*)}_2}>0,
 \qquad b<1.
\end{equation}
Now replace $v^*$ by $x^t+A^\top z^t$ and compute $\Gamma_t$
and $b_t$ from \eqref{eq:app_general_nonzero_residual} and
\eqref{eq:app_general_empirical_onsager}.
Using the threshold rule of Algorithm~\ref{alg:opnorm_cgmt_amp}
then gives the following iteration. Starting from $x^0=0$ and $z^0=y$,
choose a threshold parameter $\alpha>0$ and iterate:
\begin{equation}
\label{eq:app_amp_type_iteration}
\begin{aligned}
 v^t&=x^t+A^\top z^t,\qquad
 \theta_t=\frac{\alpha\norm{z^t}_2}{\sqrt m},\qquad
 s^t=S_{\theta_t}(v^t),\\
 \Gamma_t&=\left(1-\frac{\rho\norm{z^t}_2}{\norm{s^t}_2}\right)_+,
 \qquad b_t=\frac{\Gamma_t}{m}\#\{i:|v_i^t|>\theta_t\},\\
 x^{t+1}&=\Gamma_t s^t,\qquad
 z^{t+1}=y-Ax^{t+1}+b_tz^t.
\end{aligned}
\end{equation}
Set $\Gamma_t=b_t=0$ when $s^t=0$.
Damping is applied as in Section~\ref{subsec:opnorm_damping}.

\smallskip
\noindent\textbf{General case.}
We now seek an iteration that applies regardless of whether $y=Ax^*$ or not.
The main difference between the two cases is the relation between
$\alpha^*$ and $\norm{u^*}_2$: when $y\ne Ax^*$, they are equal,
as used in \eqref{eq:app_general_nonzero_residual}.
When $y=Ax^*$, the PO conditions only require
$\norm{u^*}_2\le\alpha^*=\rho\norm{x^*}_2$.
Substituting this value of $\alpha^*$ into
\eqref{eq:app_iteration_fixed_points_recall} gives
\begin{equation}
\label{eq:app_general_zero_residual}
 \Gamma_*=\frac{\widehat c}{\widehat c+\rho^2},\qquad b=1.
\end{equation}
We first eliminate $\alpha^*$, then use the resulting expression to
obtain a formula for $\Gamma_*$ that holds in both cases.
For fixed $x^*,u^*$, the unconstrained maximum over $\alpha$ in the PO
\eqref{eq:app_general_po_ao} occurs at $\alpha=\rho\norm{x^*}_2$.
The constraint $\alpha\ge\norm{u^*}_2=\widehat c\norm{z^*}_2$
therefore gives
\begin{equation}
\label{eq:app_continuous_alpha_maximum}
 \alpha^*
 =\operatorname*{arg\,max}_{\alpha\ge\widehat c\norm{z^*}_2}
       \left\{\rho\alpha\norm{x^*}_2-\frac{\alpha^2}{2}\right\}
 =\max\{\widehat c\norm{z^*}_2,\rho\norm{x^*}_2\}.
\end{equation}

Next, use $u^*=-\widehat c z^*$,
$v^*=x^*+A^\top z^*$, and $\widehat\theta=\lambda/\widehat c$.
Dividing the PO stationarity condition in
\eqref{eq:app_general_po_stationarity} by $\widehat c$ and writing
the norm term with a subgradient gives
\begin{equation}
\label{eq:app_continuous_proximal_stationarity}
 0\in x^*-v^*
 +\frac{\rho\alpha^*}{\widehat c}\partial\norm{x^*}_2
 +\widehat\theta\partial\norm{x^*}_1.
\end{equation}
With $\alpha^*$ fixed, this is the optimality condition for
\begin{equation}
\label{eq:app_continuous_fixed_point_proximal}
 x^*=\argmin_{x\in\R^n}\left\{
 \frac12\norm{x-v^*}_2^2
 +\frac{\rho\alpha^*}{\widehat c}\norm x_2
 +\widehat\theta\norm x_1\right\}
 =\prox_{\frac{\rho\alpha^*}{\widehat c}\norm{\cdot}_2
                 +\widehat\theta\norm{\cdot}_1}(v^*).
\end{equation}
For $S_{\widehat\theta}(v^*)\ne0$, this proximal formula gives
$x^*=\Gamma_*S_{\widehat\theta}(v^*)$, with
\begin{equation}
\label{eq:app_continuous_fixed_point_scaling}
 \Gamma_*
 =\left(1-\frac{\rho\alpha^*}
                 {\widehat c\norm{S_{\widehat\theta}(v^*)}_2}\right)_+
 =\left(1-\max\left\{
       \frac{\rho\norm{z^*}_2}{\norm{S_{\widehat\theta}(v^*)}_2},
       \frac{\rho^2\Gamma_*}{\widehat c}\right\}\right)_+.
\end{equation}
Here we used $\norm{x^*}_2=\Gamma_*\norm{S_{\widehat\theta}(v^*)}_2$
to substitute for $\alpha^*$.
Rearranging \eqref{eq:app_continuous_fixed_point_scaling} gives
\begin{equation}
\label{eq:app_continuous_fixed_point_scaling_solution}
 \Gamma_*=\min\left\{
       \left(1-\frac{\rho\norm{z^*}_2}
                         {\norm{S_{\widehat\theta}(v^*)}_2}\right)_+,
       \frac{\widehat c}{\widehat c+\rho^2}\right\}.
\end{equation}
The two factors are those in \eqref{eq:app_general_nonzero_residual}
and \eqref{eq:app_general_zero_residual}.
If $S_{\widehat\theta}(v^*)=0$, the proximal formula gives $x^*=0$.

We next choose $b_t$, which replaces $b$ in the $z$-update in
\eqref{eq:app_iteration_fixed_points_recall}.
Equation~\eqref{eq:app_general_residual_limit} gives
$b\xrightarrow{p}\bar b_*$, and the scalar AO KKT conditions in
\eqref{eq:app_general_scalar_kkt_system} give the expression in
\eqref{eq:app_general_scalar_complementarity}:
\[
 \bar b_*=\frac1\delta\E[T_*'(X_0+\tau_*Z)]
 =\frac{\bar\Gamma_*}{\delta}
   \mathbb P\{|X_0+\tau_*Z|>\theta_*\}.
\]
The empirical approximation in
\eqref{eq:app_general_empirical_onsager} then suggests using
$\Gamma_t$ and the fraction $k_t/n$ of coordinates surviving
soft thresholding at iteration $t$. With $\delta_n=m/n$, this gives
\begin{equation}
\label{eq:app_iteration_empirical_onsager}
 b_t=\frac{\Gamma_t}{m/n}\frac{k_t}{n}
     =\frac{\Gamma_t k_t}{m},\qquad
 k_t=\#\{i:|v_i^t|>\theta_t\}.
\end{equation}
This gives $b_t$ in step~\ref{step:general_shrinkage} of
Algorithm~\ref{alg:opnorm_continuous_cgmt}.
Substituting it into $z=y-Ax+bz$ gives the $z$-update in
step~\ref{step:general_z_update}.

Next, consider the second term in
\eqref{eq:app_continuous_fixed_point_scaling_solution} separately:
\[
 q:=\frac{\widehat c}{\widehat c+\rho^2}.
\]
This term caps the radial shrinkage factor $\Gamma_*$.
We use the cap $q_t$ during the iteration and write
\begin{equation}
\label{eq:app_averaged_cap_shrinkage}
 \Gamma_t=\min\left\{
 \left(1-\frac{\rho\norm{z^t}_2}{\norm{s^t}_2}\right)_+,q_t
 \right\},\qquad s^t=S_{\theta_t}(v^t).
\end{equation}
Together with $\bar x^{t+1}=\Gamma_t s^t$, this gives the
$x$-update in step~\ref{step:general_shrinkage} of
Algorithm~\ref{alg:opnorm_continuous_cgmt}.
Set $\Gamma_t=b_t=0$ when $s^t=0$.
At a fixed point with $b<1$,
\eqref{eq:app_iteration_fixed_points_recall} gives
$\norm{y-Ax^*}_2>0$ and hence $\alpha^*>\rho\norm{x^*}_2$.
For $x^*\ne0$, we obtain
\[
 \Gamma_*
 =\left(1+\frac{\rho\alpha^*}{\widehat c\norm{x^*}_2}\right)^{-1}
 <\left(1+\frac{\rho^2}{\widehat c}\right)^{-1}
 =\frac{\widehat c}{\widehat c+\rho^2}.
\]
If $x^*=0$, then $\Gamma_*=0<q$.
Thus the first term in
\eqref{eq:app_continuous_fixed_point_scaling_solution} determines
the radial shrinkage factor $\Gamma_*$.
When $b=1$, the second term is smaller than or equal to the first,
giving $\Gamma_*=q$.
At a fixed point, \eqref{eq:app_iteration_empirical_onsager} reads
$b=\Gamma_*k/m$, where $k$ counts the coordinates surviving soft thresholding.
Substituting $\Gamma_*=q$ and $b=1$ gives
\begin{equation}
\label{eq:app_averaged_cap_target}
 \frac{qk}{m}=1
 \qquad\Longrightarrow\qquad q=\frac{m}{k}.
\end{equation}
To smooth changes in the target $m/k_t$ as $k_t$ varies,
step~\ref{step:general_cap_update} of
Algorithm~\ref{alg:opnorm_continuous_cgmt} uses the averaging update:
\begin{equation}
\label{eq:app_averaged_cap_update}
 q_{t+1}=(1-\eta)q_t+\eta\frac{m}{k_t},\qquad k_t>0,\quad 0<\eta\le1.
\end{equation}
When $k_t=0$, set $q_{t+1}=q_t$.
The cap $q_t$ may exceed $1$; it is then inactive in
\eqref{eq:app_averaged_cap_shrinkage}.
At a fixed point with $k_t>0$, $q_t=m/k_t$, so
\eqref{eq:app_averaged_cap_shrinkage} gives $b_t\le1$.
The new cap $q_{t+1}$ is used in the next iteration.

\par\endgroup

\end{document}